\documentclass[11pt]{article}

\usepackage[final]{acl}

\usepackage{times}
\usepackage{latexsym}

\usepackage[T1]{fontenc}
\usepackage[utf8]{inputenc}

\usepackage{microtype}

\usepackage{inconsolata}

\usepackage{graphicx}
\usepackage{booktabs}       % professional-quality tables
\usepackage{amsfonts}       % blackboard math symbols
\usepackage{amsmath}
\usepackage{nicefrac}       % compact symbols for 1/2, etc.
\usepackage{gensymb}
\usepackage{mathptmx}
\usepackage{titling}
\usepackage{array}
\usepackage{tabularx}
\usepackage{cleveref}
\usepackage{xspace}
\usepackage{xcolor}
\usepackage{multirow}
\usepackage{natbib}
\usepackage{subcaption}
\usepackage{enumitem}
\usepackage{eucal}

\def\eg{{e.g.,}\xspace}
\def\ie{{i.e.,}\xspace}

\crefname{table}{Table}{Tables}
\crefname{figure}{Figure}{Figures}
\crefname{section}{Section}{Sections}
\crefname{appendix}{Appendix}{Appendix}

\newcommand{\ftinstruct}{\texttt{FT (Ours -- Instruct)}}
\newcommand{\ftgame}{\texttt{FT (Ours -- Game)}}
\newcommand{\ftcontexts}{\texttt{FT (Contexts)}}

\title{Learning to Understand In-Group Language through Simulation}

\author{Ne Luo$^{a}$ \quad Lea Frermann$^{a,b}$ \quad  Feng Liu$^{a}$ \quad  Christine de Kock$^{a}$ \\
$^{a}$The University of Melbourne \quad
$^{b}$The University of Tübingen \\
  \texttt{ne.luo@student.unimelb.edu.au} \quad \texttt{lea.frermann@uni-tuebingen.de} \\
  \texttt{\{feng.liu1, christine.dekock\}@unimelb.edu.au}
}

\begin{document}
\maketitle
\begin{abstract}
Community-specific (or {\it in-group}) language remains challenging for large language models (LLMs) to understand, as annotated data is scarce and such expressions are underrepresented in both models' training data and the broader population of language. This narrows the utility of LLMs, particularly in the fragmented and dynamic world of online communication. In this work, we explore whether training on simulated lexical innovations can improve LLMs’ understanding of in-group language. We investigate two simulation methods, namely, instruction-based simulation and language game-based simulation, to synthesise community-specific lexical innovations with LLMs, and use the simulated data for fine-tuning. Using data from a real-world in-group language glossary, we evaluate the models in two meaning inference tasks: explanation generation and word sense disambiguation. Experimental results suggest that fine-tuning LLMs on simulated data improves model performance in these tasks. Our findings indicate that simulation-based learning serves as a promising approach in a domain where data is scarce and expensive.\footnote{Code and data are available at \url{https://github.com/neneluo/llm-ingroup-lang}.}
\end{abstract}

\section{Introduction} 
Language is an evolving system. Online communities continuously develop community-specific lexical innovations \citep{stewart-eisenstein-2018-making, zhu-jurgens-2021-structure}, also known as \emph{in-group language}. Large language models (LLMs) demonstrate impressive performance in various natural language processing (NLP) tasks \citep{NEURIPS2020_1457c0d6}, including the understanding of word senses \citep{meconi-etal-2025-large}. However, recent work suggests their performance can be substantially degraded when encountering neologisms \citep{zheng-etal-2024-neo, NEURIPS2024_3eec719a}, rare words \citep{algayres-etal-2025-longtail}, and non-predominant word senses \citep{Navigli_2026}. In-group language is therefore challenging, as (\textit{i}) it is rare at a population level and (\textit{ii}) it evolves continuously \citep{stewart-eisenstein-2018-making}, leaving it prone to misinterpretation \citep{de-kock-etal-2026-iykyk}. The lack of ground-truth data further poses a challenge in the understanding of in-group language, as it is difficult to obtain annotated linguistic forms across different online communities \citep{lucy-bamman-2021-characterizing}.

\begin{figure}[t!]
    \centering
    \includegraphics[width=0.96\linewidth]{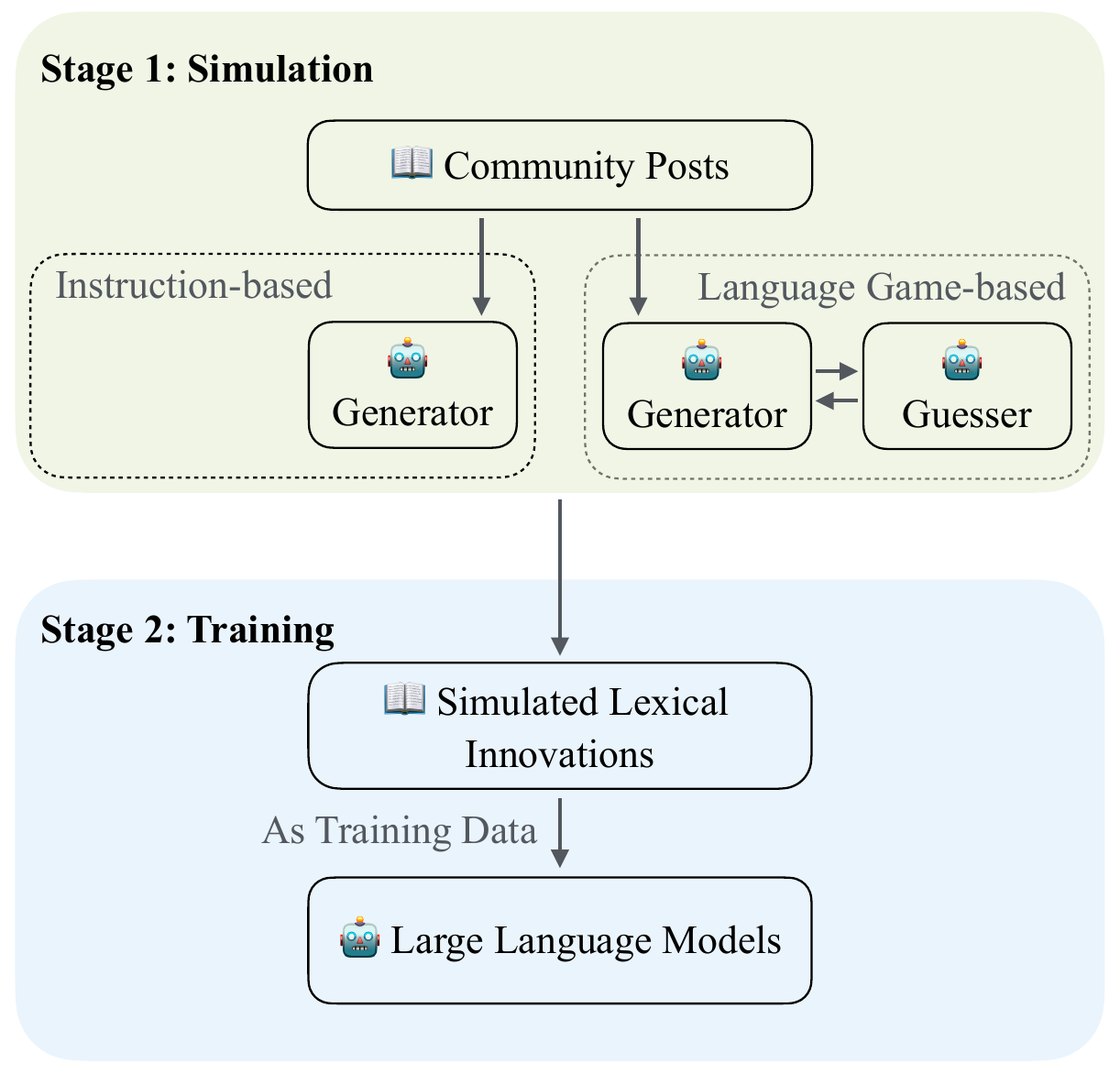}
    \caption{Overview of proposed approach for learning to understand in-group language through simulation.}
    \label{fig:demo_ingroup}   
\end{figure}

Prior work adapts general-purpose LLMs to a type of in-group language (\ie cryptolects) through specialised prompting and continued pre-training with a collected dataset, and shows that their performance can be significantly boosted \citep{de-kock-etal-2026-iykyk}. However, the performance of LLMs in the general domain of in-group language remains understudied. Moreover, in-group language evolves continuously; adapting LLMs to such evolving innovations may require resource-intensive data collection and model retraining. 

In this study, we explore simulation as a complementary approach to facilitate model adaptation to in-group language. We hypothesise that one reason limiting the capability of LLMs to handle lexical innovations is that they rely on strong priors from dominant signals in the training data. However, since in-group language is often long-tailed in word distribution, it is not well-represented during training. This is supported by recent findings that LLMs are able to reconstruct typos and scrambled words into common words \citep{ICLR2025_aef75887, wang-etal-2025-word}. We further hypothesise that training LLMs on simulated lexical innovations can elucidate the variational nature of words, thereby enhancing models' understanding of in-group language by incentivising them to infer meaning from morphological and contextual information. 

Inspired by a line of work that simulates language emergence \citep[\emph{inter alia}]{doi:10.1073/pnas.0707835105, NIPS2017_70222949, boldt2024a}, we develop two approaches, shown in \cref{fig:demo_ingroup}, to simulate the innovation of in-group language. This includes (\textit{i}) instruction-based simulation, instructing LLMs with linguistic conventions for word creation; and (\textit{ii}) language game-based simulation, instructing LLMs to play a language game that simulates the communicative function of language beyond instruction alone. We then use the simulated data as training signals for LLMs.

Using Reddit data as a source of community-specific language, we develop two evaluation tasks involving the inference of in-group meaning, explanation generation and Word Sense Disambiguation (WSD), to test LLMs' understanding of in-group language. Test data is drawn from a real-world community-specific language glossary \cite{lucy-bamman-2021-characterizing}. Experimental results suggest that fine-tuning LLMs on data synthesised via simulation improves model performance on these tasks. Language game-based simulation provides task-specific gains over instruction-based simulation.

The contributions of this work are:
\begin{itemize}[leftmargin=*]
    \item We explore simulation-based methods for synthesising in-group language data. We use this data to adapt LLMs to in-group language. Experiments suggest that it improves model performance in explanation generation and WSD.
    \item We develop two evaluation tasks that examine LLMs' performance on in-group language, providing complementary insights into their understanding of in-group language.
    \item We analyse model performance in downstream tasks involving in-group language using named entity recognition (NER). We manually annotate a dataset for NER of in-group language ($n=501$), which we release to facilitate future work.
\end{itemize}

\section{Related Work}
In this section, we briefly review related work on neologisms and rare words, in-group language, and language simulation.
\paragraph{Neologisms and Rare Words} 
Several recent works have investigated language model performance on tasks involving neologisms and rare words. \citet{zheng-etal-2024-neo} propose a neologism benchmark and show that LLM performance degrades dramatically on downstream tasks involving neologisms, \eg with an average 43\% performance decrease in machine translation. \citet{NEURIPS2024_3eec719a} propose an annually updated benchmark for evaluating LLMs on new terms, and show over 20\% performance drops across various LLMs when encountering new terms. \citet{algayres-etal-2025-longtail} propose a benchmark for evaluating language models on words in the long-tail of the training data distribution, demonstrating that language models perform poorly on rare words. This suggests a challenge in lexical generalisation that applies not only to neologisms but also to rare words. In this work, we explore improving the lexical generalisation of LLMs in terms of in-group language with minimal human annotations. 

\paragraph{In-Group Language} Recent research has explored leveraging LLMs to recognise and interpret in-group language. \citet{mendelsohn-etal-2023-dogwhistles} present the first large-scale computational research on \emph{dogwhistles}, \ie expressions that have one meaning to the general population and an additional meaning to the in-group. They curate a glossary of dogwhistles for evaluation and find that LLM performance varies across dogwhistle types. \citet{kruk-etal-2024-silent} study word-sense disambiguation by using LLMs to distinguish dogwhistles from standard language and construct a large-scale dataset, finding that LLMs' performance in automatic dogwhistle resolution remains limited.

\citet{de-kock-2025-inducing} argues that existing approaches for lexicon induction of in-group language fail to attend to its unique characteristics, including the evolving nature and the community's social structure. The author proposes a method that jointly models dynamic word and user embeddings to induce a lexicon of manosphere-specific in-group language, explicitly incorporating socio-temporal information. Then, \citet{de-kock-etal-2026-iykyk} use this method to evaluate the ability of general-purpose LLMs to recognise cryptolects, showing that their performance can be substantially boosted with domain adaptation and specialised prompting. However, their domain adaptation approach relies on large amounts of domain-specific data, which may be unavailable in many settings. In this study, we explore a complementary approach to adapt LLMs to in-group language with synthetic data. Our evaluation suite further provides a scalable and reproducible alternative to the human expert evaluation conducted by \citet{de-kock-etal-2026-iykyk}.

\paragraph{Language Simulation} Several works have explored the simulation of language emergence. \citet{doi:10.1073/pnas.0707835105} investigate language evolution through iterated learning experiments and find that language structure emerges through transmission across generations. Later works explore language emergence between neural network-based agents \citep{NIPS2017_70222949, boldt2024a}, primarily studying communication between neural agents in the context of the referential game \citep{Lewis1969} or its variants, in which two agents (a sender and a receiver) communicate about an object. The referential game is optimised by rewarding agents when communication succeeds, using methods such as reinforcement learning.

Recent work increasingly relies on LLMs to simulate human-like language. \citet{baes-etal-2025-lsc} propose an evaluation framework for lexical semantic change, in which they prompt LLMs to generate synthetic data simulating different dimensions of semantic change. \citet{tang-etal-2025-synthesizing} explore LLM-based multi-agent simulation to generate synthetic training data by prompting LLMs with role-playing instructions, and demonstrate that models trained on these data can achieve improved performance. This naturally leads to a research gap: whether it is possible to improve LLMs' understanding of in-group language by simulating such language, where data is scarce and difficult to obtain.

\section{Methodology}
\label{sec:method}
In this section, we introduce instruction-based simulation (\cref{subsec:instruction_simulation}) and language game-based simulation (\cref{subsec:game_simulation}) for in-group language, the sampling method (\cref{subsec:sampling}), and model adaptation using simulated data (\cref{subsec:adaptation}).

\begin{table*}[t]
    \centering
    \resizebox{0.98\textwidth}{!}{
    \begin{tabular}{lp{8cm}p{2cm}ll}
        \toprule
        \textbf{Community}  & \textbf{Post} & \textbf{NPMI List} & \textbf{Sampled Word} & \textbf{Innovation}\\
        \midrule
        r/zelda 
        & The scenery in Breath of the Wild is absolutely stunning. Also, I've pulled the master sword and can finally beat Lynels! 
        & Lynels 0.33
        sword 0.26
        \dots
        & Lynels
        & Lynelion \\
        \bottomrule
    \end{tabular}
    }
    \caption{An example post from the Reddit community ``zelda'' (modified for readability), sorted word NPMI list, sampled target word, and LLM-simulated lexical innovation. Lynels are monsters in the game ``The Legend of Zelda: Breath of the Wild'' that have the head of a lion and the body of a horse.}
    \label{tab:example}
\end{table*}

\subsection{Instruction-based Simulation}
\label{subsec:instruction_simulation}
Given a community $c$, a Reddit post $s$, and a sampled word $w$ ($w \in s$, see \cref{subsec:sampling} for details on sampling), an LLM-based generator is instructed to create a simulated lexical innovation $w'$. To mimic word creation patterns of real-world data, we use in-context learning to instruct the generator to replicate the most common forms of lexical innovation~\citep{xu2024word}. Specifically, we prompt the generator with the following linguistic conventions (prompt shown in \cref{tab:prompt_generator} in \cref{app:prompts}):
\begin{itemize}[leftmargin=*]
    \item \textbf{Compounding}: Creating a new word by combining two existing words \citep{DBLP:conf/cogsci/XuKF025, zheng-etal-2024-neo}, \eg combining ``smart'' and ``phone'' to form ``smartphone''.
    \item \textbf{Abbreviation}: Creating a new word by abbreviation \citep{lucy-bamman-2021-characterizing}, \eg abbreviating ``thank you'' into ``ty''.
    \item \textbf{Repurposing}: Reusing an existing word with a different meaning \citep{zheng-etal-2024-neo, lucy-bamman-2021-characterizing}, \eg using ``bug'' to refer to ``defect'' in computer software.
\end{itemize}

An example of simulated lexical innovation is shown in \cref{tab:example}. We retain only simulated data in which the generator successfully generates a lexical innovation that differs from the word's original form, and use this data to fine-tune a downstream model in the adaptation phase.

\subsection{Language Game-based Simulation} 
\label{subsec:game_simulation}
To incorporate the communicative function of language into simulation, we developed a language game inspired by the referential game \citep{Lewis1969}. The language game resembles the classical referential game in that it features a sender and a receiver, but is specifically designed for lexical innovations: two LLM-based agents are instructed to innovate a word and guess its original form. 

As in the instruction-based simulation, a generator agent is instructed to produce a simulated lexical innovation $w'$ given a community $c$, a Reddit post $s$ and a sampled word $w$. We substitute the sampled word $w$ from the post $s$ with the simulated lexical innovation $w'$, and denote the substituted post as $s'$. Given $c$, $s'$, and $w'$, a guesser agent is instructed to infer the original word $w$ (prompt shown in \cref{tab:prompt_guesser} in \cref{app:prompts}). 

The language game is considered successful if the generator agent generates a lexical innovation that is different from its original form, and the guesser agent correctly guesses the original word (cosine similarity exceeds 0.7 between the word vectors of the two words). We filter simulated data based on the outcome of the language game such that, in the adaptation phase, the model will be trained only on successful communication data from the language game. The process resembles a translation and back-translation loop that implicitly filters out uninformative words, \ie those that cannot be recovered by the guesser.

\subsection{Sampling Posts and Target Words}
\label{subsec:sampling}
We randomly sample a fixed number of seed \textit{posts} from multiple subreddits of the Reddit dataset (see \cref{subsec:simulation_setup} for data details). To mimic the group-specific nature of in-group language, we sample \textit{target words} for innovation that are closely related to the community topic, and instruct the generator agent to use the sampled word to create lexical innovations in simulation. Specifically, we use normalised pointwise mutual information (NPMI) to quantify the \textit{specificity} of words for the target community \citep{Zhang_Hamilton_Danescu-Niculescu-Mizil_Jurafsky_Leskovec_2017, lucy-bamman-2021-characterizing}. Following \citet{lucy-bamman-2021-characterizing}, we use NPMI rather than pointwise mutual information (PMI) to mitigate PMI's bias towards low-frequency words. Given word $w$ of community $c$, its NPMI is calculated as:
\begin{equation}
    \mathrm{NPMI}(w;c) = \frac{\mathrm{PMI}(w;c)}{-\log P(w, c)},
\end{equation}
where $P(w, c)$ is the joint probability of word $w$ and community $c$. $\mathrm{PMI}(w;c)$ is calculated as:
\begin{equation}
    \mathrm{PMI}(w;c) = \log\frac{P(w|c)}{P(w)},
\end{equation}
where $P(w|c)$ is the probability of the occurrence of word $w$ in community $c$, and $P(w)$ is the probability of $w$ in any community. Intuitively, a positive (negative) PMI indicates $w$ occurs relatively more (less) frequently in $c$ than expected. We rank all non-stop words in a post by NPMI and randomly select a target word from the top-5 candidates from the ranked list to introduce some diversity (see Table~\ref{tab:example} for an illustration).\footnote{We also experimented with alternative strategies for sampling, including incorporating perplexity to sample words that are more difficult to guess based on contexts. Experimental results do not suggest substantial difference in adaptation.}

\subsection{Model Adaptation}
\label{subsec:adaptation}
We use our corpus of simulated innovations to adapt LLMs to in-group language understanding. During adaptation, models are tasked with predicting a synonym given a simulated innovation $w'$, a subreddit $c$, and a context $s'$ containing $w'$. The prediction target is the original word $w$. This setup trains the model to infer lexical meanings without training it to adhere to specific downstream task answer formats. Models are trained using Supervised Fine-Tuning (SFT) with Low-Rank Adaptation \citep[LoRA;][]{hu2022lora} on formatted simulated data. For each training sample, the task instruction (\cref{tab:prompt_training} in \cref{app:prompts}) asks the model to predict a synonym of the lexical innovation $w'$ given the information $t = (s', w', c)$. The model, parameterised by $\theta$, is trained to minimise the negative log-likelihood loss:
\begin{equation}
    \mathcal{L_{\mathrm{SFT}}} = - \sum_{i=1}^{n}{\log P(w_i|t, w_{<i}; \theta)},
\end{equation}
where $w_i$ is the $i$-th token in the target word $w$, $n$ is the length of target sequence, and $w_{<i}$ denotes the preceding target tokens.

\section{In-Group Language Simulation}
\label{sec:simulation}
In-group language simulation aims to simulate community-specific lexical innovations by imitating their word formation processes and statistical patterns, providing synthetic training data to improve LLMs' ability to understand them. In this section, we describe our experimental setup for in-group language simulation (\cref{subsec:simulation_setup}), including the models, simulation data and evaluation metrics, and report simulation results (\cref{subsec:simulation_results}).

\subsection{Experimental Setup}
\label{subsec:simulation_setup}
\paragraph{Models} 
We conduct experiments on the Llama 3 model family \citep{grattafiori2024llama3herdmodels}, including \texttt{Llama-3.2-1B-Instruct}, \texttt{Llama-3.1-8B-\allowbreak Instruct}, and \texttt{Llama-3.1-70B-}\texttt{Instruct}.

\paragraph{Simulation Data}
We conduct the simulation on the basis of Reddit posts from 2010 to 2021 from a publicly accessible dataset, originally from Pushshift \citep{Baumgartner_Zannettou_Keegan_Squire_Blackburn_2020}.\footnote{\url{https://huggingface.co/datasets/sentence-transformers/reddit-title-body}} Each subreddit represents a topic-based community, making it suitable to study community-specific language. We randomly split the dataset into training (50\%), validation (25\%), and test sets (25\%) and discard exact duplicate posts in the dataset. Data statistics of the Reddit dataset are shown in \cref{tab:data_statistics_reddit} in \cref{app:data_statistics}. We conduct the simulation using randomly selected posts from the training set as seed posts (the specific amount is reported along with the results in \cref{subsec:simulation_results}).
 
\paragraph{Evaluation Metrics}
We evaluate the simulation pipeline through two metrics: \textit{(i)} $S_{Instruct}$, the percentage of simulation rounds in which the generator successfully produces a lexical innovation differs from the target word under instruction-based simulation; and \textit{(ii)} $S_{Game}$, the percentage of simulation rounds in which the generator produces a lexical innovation that differs from the target word and the guesser produces a guess in the language game-based simulation, and cosine similarity of the word vectors \citep{grave-etal-2018-learning} between the target word and the guess exceeds a threshold of 0.7. 

\begin{table}[t]
    \centering
    \resizebox{0.48\textwidth}{!}{
    \begin{tabular}{lccccccc}
        \toprule
        \multirow{2}{*}{\textbf{Model}}  & \multicolumn{2}{c}{\textbf{Random}} & \multicolumn{2}{c}{\textbf{NPMI-based}} \\
        & $S_{Instruct}$ & $S_{Game}$ & $S_{Instruct}$ & $S_{Game}$ \\
        \midrule
        \texttt{Llama-3.2-1B-Instruct}   & 76.20 & 2.90& 83.70 & 4.10 \\
        \texttt{Llama-3.1-8B-Instruct}   & 99.00 & 9.40 & 99.10 & 14.90 \\
        \texttt{Llama-3.1-70B-Instruct}  & \textbf{99.40} & \textbf{17.50} & \textbf{99.60} & \textbf{29.90} \\
        \bottomrule
    \end{tabular}
    }
    \caption{Simulation success rates (\%) on models of different scales and sampling strategies.}
    \label{tab:ablation_simulation_scale}
\end{table}

\subsection{Results}
\label{subsec:simulation_results}
\paragraph{Effects of Model Scale} 
\cref{tab:ablation_simulation_scale} presents the simulation results across model scales over 1,000 simulation rounds. Models show higher success rates as model scale increases in both simulation methods, suggesting that larger models exhibit greater capabilities in simulation. $S_{Instruct}$ is higher than $S_{Game}$ in all models, suggesting that simulating the communicative function of language filters out a large proportion of innovations, \ie only a small proportion of simulated lexical innovations may be recovered through contexts and morphological cues. \texttt{Llama-3.2-1B-Instruct} shows lower $S_{Instruct}$ than other models. Qualitative analysis suggests that the smaller model does not always follow the instruction well and sometimes generates lexical innovations identical to original words, leading to lower success rates. The larger models, including \texttt{Llama-3.1-8B-\allowbreak Instruct} and \texttt{Llama-3.1-70B-Instruct}, follow the instruction well with $S_{Instruct} > 99\%$, suggesting near-perfect scores. We use the medium-sized model \texttt{Llama-3.1-8B-Instruct} for adaptation experiments to balance model capability and computational resources.\footnote{To generate data for adaptation experiments, we run 58,103 simulation rounds with \texttt{Llama-3.1-8B-Instruct}. Result of $S_{Instruct}$ and $S_{Game}$ is 98.94\% and 16.76\%, respectively.}

\paragraph{Effects of Sampling Strategy} 
We investigate language game success rates comparing two sampling strategies for selecting words from posts: \textit{(i)} random, where a random word is selected; \textit{(ii)} NPMI-based sampling, as described in \cref{subsec:sampling}. Results are shown in \cref{tab:ablation_simulation_scale}. The language game with the NPMI-based sampling strategy shows higher success rates than with random sampling, suggesting it increases the probability of identifying meaningful words in posts for simulation. We use the NPMI-based sampling strategy for adaptation experiments.

\section{In-Group Language Understanding}
We investigate in-group language understanding through tasks that require inferring the meaning of community-specific expressions, and explore whether adapting LLMs through fine-tuning on simulated in-group language can improve this ability. In this section, we describe our experimental setup for model adaptation (\cref{subsec:adaptation_setup}), including the models, evaluation data, evaluation tasks and metrics, and report adaptation results (\cref{subsec:adaptation_results}).

\subsection{Experimental Setup}
\label{subsec:adaptation_setup}
\subsubsection{Models} 
For adaptation, we conduct experiments on \texttt{Llama-3.1-8B-Instruct}. We use the instruction- and language game-based simulated data for model adaptation, denoting the resulting models as \ftinstruct\ and \ftgame, respectively. All models are fine-tuned on 9,000 successfully simulated instances, generated from randomly selected Reddit posts. Training and inference details are described in \cref{app:training_details}. 

\paragraph{Baselines}
We compare models trained on simulated data with two baselines: \textit{(i)} base model, where the model is not further fine-tuned, and \textit{(ii)} \ftcontexts, where the model is fine-tuned on 9,000 randomly selected Reddit posts with continued pre-training to assess the benefit of simple additional exposure to the Reddit domain. We also report results on \texttt{Gemini-3-Flash-preview}\footnote{\url{https://aistudio.google.com/docs/models/gemini-3-flash-preview}}, a powerful proprietary model, as an external reference.

\subsubsection{Evaluation Data}
\label{subsubsec:adaptation_setup_data}
To evaluate our models' ability to understand novel words, we require an inventory of attested lexical innovations in Reddit in-group language.
\paragraph{In-Group Language Glossary}
We construct our evaluation tasks using the glossary from \citet{lucy-bamman-2021-characterizing}, which contains naturally occurring community-specific terms and descriptions collected from 57 subreddits. We randomly select 7 subreddits and use all associated terms to form a holdout set. We then randomly split the terms from the remaining 50 subreddits into a validation and a test set. As the glossary does not include contexts of in-group language usage, and previous work shows contexts are beneficial for decoding in-group language \citep{de-kock-etal-2026-iykyk}, we retrieve ten contexts for each term in the glossary from the Reddit validation and test sets. We use exact match to identify posts containing the glossary terms in the target community, filter out contexts that contain the full description or share three or more consecutive words with it, and rank the retrieved contexts against the descriptions of terms using a CrossEncoder.\footnote{\url{https://www.sbert.net/docs/pretrained-models/ce-msmarco.html}} We retain unique words within each community with at least ten contexts (58\% of the original data). Data statistics are shown in \cref{tab:data_statistics_glossary} in \cref{app:data_statistics}.

\paragraph{Data Contamination Test}
As the glossary was released prior to the publication of models included in experiments, we use CoDeC \citep{ICLR2026_033f2b82} to examine the effect of data contamination in it. This method examines whether a particular dataset is memorised in the training distribution of an LLM based on its in-context learning behaviour. Lower scores are better, and the authors find that scores below 60\% are observed for nearly all unseen datasets \citep{ICLR2026_033f2b82}. The result in \texttt{Llama-3.1-8B-Instruct} is 25.9\%, which does not suggest evidence for data contamination.

\begin{table*}[t]
    \centering
    \resizebox{\textwidth}{!}{
    \begin{tabular}{lcccccccc}
        \toprule
        \multirow{2}{*}{\textbf{Model}} & \multicolumn{3}{c}{\textbf{Explanation (BERTScore)}} & \multicolumn{3}{c}{\textbf{Explanation (LLM-as-a-judge)}}& \textbf{WSD}\\
        \cmidrule(lr){2-4} \cmidrule(lr){5-7} \cmidrule(lr){8-8}
        &\textbf{Precision $\uparrow$} &\textbf{Recall $\uparrow$} &\textbf{F1 $\uparrow$} & \textbf{Good $\uparrow$} & \textbf{Bad $\downarrow$} & \textbf{Borderline $\downarrow$} & \textbf{F1 $\uparrow$} \\
        \midrule 						
        \textbf{\textit{Gemini-3-Flash-preview}}& $ 0.04\pm0.00 $ & $0.27\pm0.01 $ & $0.15\pm0.00 $ & $51.71\pm0.42 $ & $7.80\pm0.19 $ & $40.49\pm0.56 $ & $0.96\pm0.00  $\\
        \midrule
        \multicolumn{2}{l}{\textbf{\textit{Llama-3.1-8B-Instruct}}} \\ 	
        Base Model              &$ -0.20\pm0.00	$ & $0.16\pm0.00	$ & $-0.03\pm0.00	$ & $33.95\pm1.22	$ & $\mathbf{15.33\pm0.23}	$ & $50.72\pm1.39	$ & $0.87\pm0.00$ \\
        + FT (Contexts)         &$ -0.14\pm0.01	$ & $0.18\pm0.00	$ & $0.02\pm0.00	$ & $31.02\pm0.46	$ & $19.49\pm0.19	$ & $49.49\pm0.48	$ & $0.86\pm0.00$ \\
        + FT (Ours - Instruct)  &$ \mathbf{0.03\pm0.01}	$ & $\mathbf{0.19\pm0.00}	$ & $\mathbf{0.11\pm0.01}	$ & $36.88\pm0.19	$ & $24.17\pm1.32	$ & $38.94\pm1.14	$ & $\mathbf{0.90\pm0.00}$ \\
        + FT (Ours - Game)      &$ 0.01\pm0.02	$ & $\mathbf{0.19\pm0.00}	$ & $0.10\pm0.02	$ & $\mathbf{40.77\pm1.28}	$ & $21.56\pm2.04	$ & $\mathbf{37.68\pm2.17}	$ & $\mathbf{0.90\pm0.00}$ \\
        \bottomrule
    \end{tabular}						
    }
    \caption{Test set results across three runs in fine-tuning LLMs using simulated data. FT indicates fine-tuned models.}
    \label{tab:results_main_adaptation_test_set} 
\end{table*}

\subsubsection{Evaluation Tasks and Metrics} 
\label{subsubsec:adaptation_evaluation_task_metrics}
Inspired by the task setup from \citet{meconi-etal-2025-large} for examining LLM lexical understanding from generation and word sense disambiguation (WSD), we construct two analogous tasks to examine LLMs' understanding of in-group language based on the glossary from \citet{lucy-bamman-2021-characterizing} introduced in \cref{subsubsec:adaptation_setup_data}. 

\paragraph{Explanation Generation} Given a term from a subreddit and its context, the model is tasked with generating an explanation for it (prompt shown in \cref{tab:prompt_explanation_generation} in \cref{app:prompts}). We evaluate with \textit{(i)} rescaled BERTScore \citep{Zhang2020BERTScore}: measures sentence-level similarity between the model generation and the glossary description by matching maximum cosine similarities between token-level contextual embeddings. The score is linearly rescaled using an empirically estimated baseline, such that a rescaled score $>0$ indicates greater similarity than the baseline. \textit{(ii)} LLM-as-a-judge: an LLM judge is prompted to classify the model generation into three categories (\emph{Good}, \emph{Bad}, and \emph{Borderline}), comparing it with the glossary description. We employ \texttt{Qwen3-14B} \citep{yang2025qwen3technicalreport} for evaluation, as it is in a different model family compared to the models in adaptation experiments (prompt shown in \cref{tab:prompt_explanation_generation_llm_judge} of \cref{app:prompts}).

\paragraph{Word Sense Disambiguation (WSD)} 
Given a term from a subreddit and its context, along with four sense description options, the model is tasked with selecting a correct option (prompt shown in \cref{tab:prompt_wsd} in \cref{app:prompts}). Options include a description from the glossary as the ground-truth option and three other options: \textit{(i)} a word sense from WordNet \citep{10.1145/219717.219748} if it exists for the given term; \textit{(ii)} a description of other terms from the same subreddit; and \textit{(iii)} one or more descriptions of terms from one or more different subreddits. We evaluate the F1 of the model generation against the ground-truth option.

\subsection{Results}
\label{subsec:adaptation_results}

\paragraph{Explanation Generation}
Results on the test set (\cref{tab:results_main_adaptation_test_set} - \texttt{Llama-3.1-8B-Instruct}) suggest that models fine-tuned with simulated data, generated from either instruction-based or language game-based simulation, achieve higher F1 and larger proportions of \emph{Good} explanations than the base model and \ftcontexts. The fine-tuned models with simulated data also show a narrower gap to the closed-source model \texttt{Gemini-3-Flash-preview} compared to the base model. Results on the validation set and holdout set, shown in \cref{tab:results_main_adaptation_validation_set} and \cref{tab:results_main_adaptation_heldout_set} in \cref{app:results}, suggest similar patterns of increased F1 and proportions of \emph{Good} explanations. We conclude that fine-tuning LLMs with simulated data can improve the model performance on explanation generation for in-group lexical innovations. 

The two evaluation metrics differ when comparing the two simulation methods: BERTScore favours models fine-tuned with instruction-based simulation data, and the LLM judge favours models fine-tuned with language game-based simulation data. This divergence may reflect differences in aspects the two metrics capture. BERTScore evaluates sentence-level semantic similarity between two explanations by comparing token-level contextual embeddings, whereas the LLM judge evaluates the overall adequacy of explanations and may accept more broadly semantically similar expressions. Qualitative analysis of the validation set results provides some support for this. For example, a term ``apm'' from subreddit ``walmart'' is described as ``asset protection manager'' in the glossary, and the model-generated explanation is ``apm stands for asset protection manager.'' While the LLM judge classifies this output as \emph{Good}, the BERTScore F1 for this output is 0.24, suggesting the LLM judge is more accepting of minor format divergence or paraphrasing. As the practical goal of this task is to produce explanations that are semantically equivalent and do not need to match specific wording or formats, the LLM judge likely aligns more closely with the intended use of the task, suggesting that fine-tuning on language game-based innovations yields better results compared to fine-tuning on instruction-based data.

\paragraph{Word Sense Disambiguation (WSD)} 
\cref{tab:results_main_adaptation_test_set} (right) shows the WSD results on the test set. WSD requires the model to select a sense from multiple options, requiring it to infer word meaning based on context and morphological information. It mitigates confounding factors, such as differences in explanation format, in the explanation generation task. Results suggest that fine-tuning \texttt{Llama-3.1-8B-Instruct} on both instruction-based and language game-based simulated data improves model performance over the base model and \ftcontexts, with the two simulation methods showing matching performance. \texttt{Gemini-3-Flash-preview} achieves near-perfect results in this task, and fine-tuning helps the smaller-sized model \texttt{Llama-3.1-8B-Instruct} narrow the performance gap to it. Results on the validation set and holdout set, shown in \cref{tab:results_main_adaptation_validation_set} and \cref{tab:results_main_adaptation_heldout_set} in \cref{app:results}, suggest similar patterns, \ie that the fine-tuned model shows higher F1 compared to the base model and \ftcontexts.

\begin{figure*}[t]
    \centering
    \begin{subfigure}[t]{0.39\linewidth}
        \centering
        \includegraphics[width=\linewidth]{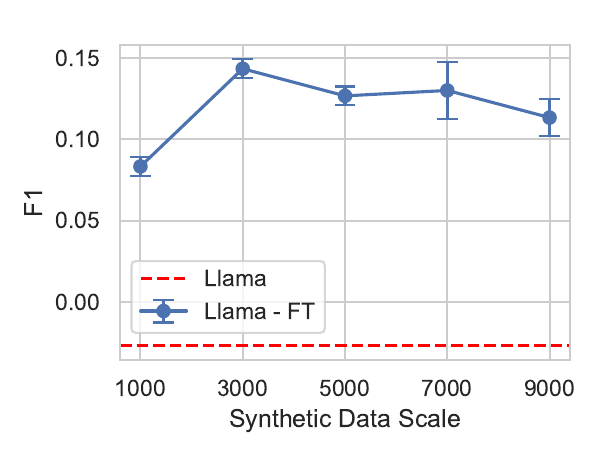}
        \caption{Explanation Generation.}
        \label{fig:sub1}
    \end{subfigure}
    \begin{subfigure}[t]{0.39\linewidth}
        \centering
        \includegraphics[width=\linewidth]{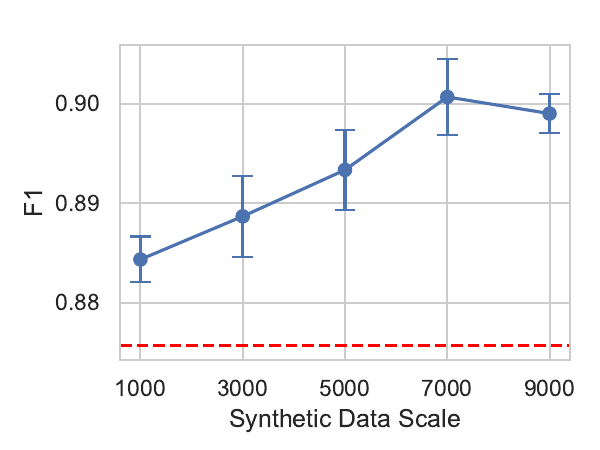}
        \caption{WSD.}
        \label{fig:sub2}
    \end{subfigure}
    \caption{Effects of synthetic data scale on \texttt{Llama-3.1-8B-Instruct} across three runs on language game-based simulated data at different scales. FT indicates fine-tuned models.}
    \label{fig:ablation_scaling}
\end{figure*}

\paragraph{Effects of Synthetic Data Scale for Adaptation} 
Results on the validation set in \cref{fig:ablation_scaling} suggest that the fine-tuned model consistently outperforms the base model in explanation generation and WSD across the data scales we experimented with. While we observe a benefit of increasing data sizes for WSD, the smallest set of 1000 examples appears to be sufficient for explanation generation, where we do not observe an increase in performance with more data.

\paragraph{Effects of Adaptation for Downstream Tasks} 
We investigate how adaptation using simulated data affects downstream tasks that do not directly involve meaning inference, using Named Entity Recognition (NER) as a case study. In this task, the model predicts the entity type of a target term given contexts and tag descriptions (prompt shown in \cref{tab:prompt_ner} in \cref{app:prompts}). We annotate a 501-word subset from the validation set of the in-group language glossary for this task, following the six-category scheme as in WNUT2017 \citep{derczynski-etal-2017-results}, in addition to an ``O'' tag, \ie not a named entity (annotation details shown in \cref{app:ner}). We evaluate models' prediction accuracy in two sets: \textit{(i)} All, which includes both entity and non-entity terms, and \textit{(ii)} Entity, which only includes entity terms. Results of \texttt{Llama-3.1-8B-Instruct} in \cref{tab:results_ner} suggest fine-tuned models do not outperform the base model. One possible explanation is that further supervised fine-tuning can weaken models' previously acquired abilities \citep{ICLR2026_618c95f4}. Results of \ftgame~are closer to the base model and outperform \ftinstruct, suggesting that language game-based simulated data may preserve NER ability better. The low NER (All) accuracy further suggests that \texttt{Llama-3.1-8B-Instruct} struggles to distinguish entities from non-entities, whereas the advantage of \texttt{Gemini-3-Flash-preview} largely comes from it. This suggests that while the model fine-tuned with simulated data showed improved performance in explanation generation and WSD, it does not necessarily transfer to the downstream task of NER. 

\begin{table}[t!]
    \centering
    \resizebox{0.47\textwidth}{!}{
    \begin{tabular}{lcc}
        \toprule
        \multirow{2}{*}{\textbf{Model}} & \multicolumn{2}{c}{\textbf{NER}}\\
        \cmidrule(lr){2-3}
        & \textbf{All - Acc $\uparrow$} & \textbf{Entity - Acc $\uparrow$}\\
        \midrule
        \textbf{\textit{Gemini-3-Flash-preview}} & $82.70\pm0.98$ & $63.92\pm1.22$ \\
        \midrule
        \multicolumn{2}{l}{\textbf{\textit{Llama-3.1-8B-Instruct}}} \\
        Base Model              & $\mathbf{28.54\pm0.53} $ & $\mathbf{58.82\pm0.59} $\\
        + FT (Ours - Instruct)  & $21.89\pm0.61 $ & $54.32\pm0.68 $\\
        + FT (Ours - Game)      & $28.21\pm0.61 $ & $58.04\pm0.34 $\\
        \bottomrule
    \end{tabular}						
    }
    \caption{Effects of adapting LLMs to in-group language using simulated data for a downstream task: Named Entity Recognition (NER). Acc: accuracy (\%).}
    \label{tab:results_ner} 
\end{table}

\begin{table*}[t]
    \centering
    \resizebox{\textwidth}{!}{
    \begin{tabular}{lcccccccc}
        \toprule
        \multirow{2}{*}{\textbf{Model}} & \multicolumn{4}{c}{\textbf{Explanation Generation}} & \textbf{WSD} & \multicolumn{2}{c}{\textbf{NER}}\\
        \cmidrule(lr){2-5} \cmidrule(lr){6-6} \cmidrule(lr){7-8}
        &\textbf{F1 $\uparrow$} & \textbf{Good $\uparrow$} & \textbf{Bad $\downarrow$} & \textbf{Borderline $\downarrow$} & \textbf{F1 $\uparrow$} & \textbf{All - Acc $\uparrow$} & \textbf{Entity - Acc $\uparrow$}\\
        \midrule
        Base Model              & $-0.03\pm0.01 $ & $34.44\pm0.98 $ & $\mathbf{13.52\pm0.64} $ & $52.04\pm1.61 $ & $0.88\pm0.00 $ & $\mathbf{28.54\pm0.53} $ & $\mathbf{58.82\pm0.59} $\\
        + FT (Uninformative)     & $0.05\pm0.00 $& $35.85\pm1.45 $& $16.26\pm0.54 $& $47.89\pm1.26 $& $0.89\pm0.00 $& $24.82\pm0.61 $& $57.65\pm1.77$\\
        + FT (Random) & $\mathbf{0.14\pm0.02} $& $38.14\pm0.71 $& $21.67\pm1.66 $& $40.19\pm0.96 $& $\mathbf{0.90\pm0.00} $& $25.75\pm1.31 $& $58.43\pm2.23$\\
        + FT (Simulation)   & $0.11\pm0.01 $& $\mathbf{41.82\pm0.79} $& $18.87\pm0.19 $& $\mathbf{39.31\pm0.93} $& $\mathbf{0.90\pm0.00} $& $28.21\pm0.61 $& $58.04\pm0.34$\\
        \bottomrule
    \end{tabular}						
    }
    \caption{Adaptation results for \texttt{Llama-3.1-8B-Instruct} on the simulated lexical innovations and two variants: \textit{(i)} an uninformative word "\texttt{[MASK]}", and \textit{(ii)} a random string. Acc: accuracy (\%).}
    \label{tab:ablation_adaptation_uninformative} 
\end{table*}
\paragraph{Disentangling the Effects of Simulation-based Fine-tuning}
We investigate which properties of the simulation-based fine-tuning drive the change over the base model by comparing fine-tuning models with language game simulated lexical innovations with two variants on the same Reddit contexts: (\textit{i}) an uninformative word (\ie ``\texttt{[MASK]}''), to examine the effects of contextual exposure and the fine-tuning objective; and (\textit{ii}) a random string composed of five random characters, to examine the effects of lexical variability. Results on the validation set in \cref{tab:ablation_adaptation_uninformative} suggest that the model fine-tuned with uninformative words performs better than the base model in explanation generation and WSD, suggesting that contextual exposure and the fine-tuning objective contribute to part of the improvement. The model fine-tuned on random strings outperforms the model fine-tuned on the uninformative word on all tasks, suggesting that lexical variability contributes beyond contextual exposure and the fine-tuning objective. Fine-tuning on simulated innovations provides task-specific additional benefits over random strings. Specifically, the model shows a larger proportion of \emph{Good} and fewer \emph{Bad}/\emph{Borderline} explanations in explanation generation, as well as higher NER (All) accuracy. Results on other metrics are largely comparable if considering the variance. These results suggest that fine-tuning models with unfamiliar and variable lexical forms may make a major contribution to the model's improved ability to interpret in-group language, while linguistic plausibility of lexical forms provides task-specific additional gain.  

\section{Conclusion}
In this work, we explore improving LLMs' understanding of in-group language through fine-tuning with simulated data. We develop two LLM-based approaches to simulate in-group language: instruction-based simulation and language game-based simulation. The simulation process aims to mimic salient characteristics of in-group language by incorporating an established set of word formation processes and community-specific statistical patterns. To assess LLMs' ability to infer the meanings of in-group language, we further construct two evaluation tasks, explanation generation and word sense disambiguation, based on a real-world glossary of in-group language. Experimental results suggest that fine-tuning LLMs on simulated data improves their performance on both tasks. This work suggests the potential of simulation as a complementary approach to improving LLMs’ ability to infer the meanings of in-group language, particularly in scenarios where real-world annotated data is scarce and difficult to obtain.

\section*{Limitations}
The work has several limitations. First, due to constraints in Reddit data availability, this work uses data up to 2021 and therefore may not reflect more recent linguistic phenomena. Second, the simulation experiment considers a common yet incomplete set of linguistic conventions (omitting strategies like blending or derivation), and hence does not fully represent the diverse mechanisms through which humans innovate new words. Third, the data and annotations used in our evaluation may contain noise and inconsistencies. Specifically, the evaluation tasks are constructed using an existing glossary from \citet{lucy-bamman-2021-characterizing}, which was originally introduced as a linguistic resource rather than a benchmark for model evaluation. Additionally, as the contexts used in our evaluation tasks are automatically selected through a ranking-based approach, they contain some noise: some contexts contain explicit target word cues despite our attempts to filter them out, and others do not refer to the intended word meaning specified in the glossary. However, identifying appropriate contexts for in-group language is inherently challenging, as individuals outside a community often lack the necessary domain knowledge to reliably interpret its language. Manually selecting appropriate contexts from a vast set of candidates without sufficient domain expertise is thus both impractical and susceptible to subjective judgments. Alternative approaches, such as omitting contexts or selecting contexts randomly, are also suboptimal, as they undermine the validity of meaning inference tasks and can introduce additional noise. We therefore adopt ranking-based selection and filtering as a pragmatic trade-off between evaluation quality and feasibility. Furthermore, as all models are evaluated using the same set of (noisy) contexts and evaluation criteria, the experimental results still reflect reliable relative patterns of performance across models.

\section*{Ethical Considerations}
Reddit's subreddit structure makes it a natural incubator of community-specific language and therefore a suitable source to study it. However, the use of Reddit data requires careful consideration, and we mitigate the risk in multiple ways. The Reddit data used in this work is a publicly accessible dataset\footnote{\url{https://huggingface.co/datasets/sentence-transformers/reddit-title-body}} originally from Pushshift \citep{Baumgartner_Zannettou_Keegan_Squire_Blackburn_2020}. The dataset includes only the title, body, and subreddit name of Reddit posts and is not associated with account information, therefore reducing the risk of identification. Furthermore, we use the data only at an aggregate level and avoid presenting real examples of community posts in the paper. The use of the Reddit data in this study was approved by the Office of Research Ethics and Integrity at the University of Melbourne (reference number: 2026-36441-80185-1).

\section*{Acknowledgments}
This research was supported by the University of Melbourne's Research Computing Services. NL is supported by the Melbourne Research Scholarship.

\bibliography{custom}

@inproceedings{NEURIPS2020_1457c0d6,
 author = {Brown, Tom and Mann, Benjamin and Ryder, Nick and Subbiah, Melanie and Kaplan, Jared D and Dhariwal, Prafulla and Neelakantan, Arvind and Shyam, Pranav and Sastry, Girish and Askell, Amanda and Agarwal, Sandhini and Herbert-Voss, Ariel and Krueger, Gretchen and Henighan, Tom and Child, Rewon and Ramesh, Aditya and Ziegler, Daniel and Wu, Jeffrey and Winter, Clemens and Hesse, Chris and Chen, Mark and Sigler, Eric and Litwin, Mateusz and Gray, Scott and Chess, Benjamin and Clark, Jack and Berner, Christopher and McCandlish, Sam and Radford, Alec and Sutskever, Ilya and Amodei, Dario},
 booktitle = {Advances in Neural Information Processing Systems},
 editor = {H. Larochelle and M. Ranzato and R. Hadsell and M.F. Balcan and H. Lin},
 pages = {1877--1901},
 publisher = {Curran Associates, Inc.},
 title = {Language Models are Few-Shot Learners},
 url = {https://proceedings.neurips.cc/paper_files/paper/2020/file/1457c0d6bfcb4967418bfb8ac142f64a-Paper.pdf},
 volume = {33},
 year = {2020}
}

@inproceedings{mendelsohn-etal-2023-dogwhistles,
    title = "From Dogwhistles to Bullhorns: Unveiling Coded Rhetoric with Language Models",
    author = "Mendelsohn, Julia  and
      Le Bras, Ronan  and
      Choi, Yejin  and
      Sap, Maarten",
    editor = "Rogers, Anna  and
      Boyd-Graber, Jordan  and
      Okazaki, Naoaki",
    booktitle = "Proceedings of the 61st Annual Meeting of the {A}ssociation for {C}omputational {L}inguistics (Volume 1: Long Papers)",
    month = jul,
    year = "2023",
    address = "Toronto, Canada",
    publisher = "Association for Computational Linguistics",
    url = "https://aclanthology.org/2023.acl-long.845/",
    doi = "10.18653/v1/2023.acl-long.845",
    pages = "15162--15180"
}

@inproceedings{kruk-etal-2024-silent,
    title = "Silent Signals, Loud Impact: {LLM}s for Word-Sense Disambiguation of Coded Dog Whistles",
    author = "Kruk, Julia  and
      Marchini, Michela  and
      Magu, Rijul  and
      Ziems, Caleb  and
      Muchlinski, David  and
      Yang, Diyi",
    editor = "Ku, Lun-Wei  and
      Martins, Andre  and
      Srikumar, Vivek",
    booktitle = "Proceedings of the 62nd Annual Meeting of the {A}ssociation for {C}omputational {L}inguistics (Volume 1: Long Papers)",
    month = aug,
    year = "2024",
    address = "Bangkok, Thailand",
    publisher = "Association for Computational Linguistics",
    url = "https://aclanthology.org/2024.acl-long.675/",
    doi = "10.18653/v1/2024.acl-long.675",
    pages = "12493--12509"
}

@inproceedings{de-kock-2025-inducing,
    title = "Inducing lexicons of in-group language with socio-temporal context",
    author = "de Kock, Christine",
    editor = "Che, Wanxiang  and
      Nabende, Joyce  and
      Shutova, Ekaterina  and
      Pilehvar, Mohammad Taher",
    booktitle = "Proceedings of the 63rd Annual Meeting of the {A}ssociation for {C}omputational {L}inguistics (Volume 1: Long Papers)",
    month = jul,
    year = "2025",
    address = "Vienna, Austria",
    publisher = "Association for Computational Linguistics",
    url = "https://aclanthology.org/2025.acl-long.650/",
    doi = "10.18653/v1/2025.acl-long.650",
    pages = "13281--13291",
    ISBN = "979-8-89176-251-0"
}

@inproceedings{stewart-eisenstein-2018-making,
    title = "Making ``fetch'' happen: The influence of social and linguistic context on nonstandard word growth and decline",
    author = "Stewart, Ian  and
      Eisenstein, Jacob",
    editor = "Riloff, Ellen  and
      Chiang, David  and
      Hockenmaier, Julia  and
      Tsujii, Jun{'}ichi",
    booktitle = "Proceedings of the 2018 Conference on Empirical Methods in Natural Language Processing",
    month = oct # "-" # nov,
    year = "2018",
    address = "Brussels, Belgium",
    publisher = "Association for Computational Linguistics",
    url = "https://aclanthology.org/D18-1467/",
    doi = "10.18653/v1/D18-1467",
    pages = "4360--4370"
}

@article{xu2024word,
  title={Word reuse and combination support efficient communication of emerging concepts},
  author={Xu, Aotao and Kemp, Charles and Frermann, Lea and Xu, Yang},
  journal={Proceedings of the National Academy of Sciences},
  volume={121},
  number={46},
  pages={e2406971121},
  year={2024},
  publisher={National Academy of Sciences}
}

@inproceedings{DBLP:conf/cogsci/XuKF025,
  author       = {Aotao Xu and
                  Charles Kemp and
                  Lea Frermann and
                  Yang Xu},
  editor       = {David Barner and
                  Neil Bramley and
                  Azzurra Ruggeri and
                  Caren M. Walker},
  title        = {Modelling compounding across languages with analogy and composition},
  booktitle    = {Proceedings of the 47th Annual Meeting of the Cognitive Science Society,
                  CogSci 2025, San Francisco, CA, USA, July 30 - August 2, 2025},
  publisher    = {cognitivesciencesociety.org},
  year         = {2025},
  url          = {https://escholarship.org/uc/item/7k26z883},
  bibsource    = {dblp computer science bibliography, https://dblp.org}
}

@article{lucy-bamman-2021-characterizing,
    title = "Characterizing {E}nglish Variation across Social Media Communities with {BERT}",
    author = "Lucy, Li  and
      Bamman, David",
    editor = "Roark, Brian  and
      Nenkova, Ani",
    journal = "Transactions of the Association for Computational Linguistics",
    volume = "9",
    year = "2021",
    address = "Cambridge, MA",
    publisher = "MIT Press",
    url = "https://aclanthology.org/2021.tacl-1.33/",
    doi = "10.1162/tacl_a_00383",
    pages = "538--556"
}

@inproceedings{zheng-etal-2024-neo,
    title = "{NEO}-{BENCH}: Evaluating Robustness of Large Language Models with Neologisms",
    author = "Zheng, Jonathan  and
      Ritter, Alan  and
      Xu, Wei",
    editor = "Ku, Lun-Wei  and
      Martins, Andre  and
      Srikumar, Vivek",
    booktitle = "Proceedings of the 62nd Annual Meeting of the {A}ssociation for {C}omputational {L}inguistics (Volume 1: Long Papers)",
    month = aug,
    year = "2024",
    address = "Bangkok, Thailand",
    publisher = "Association for Computational Linguistics",
    url = "https://aclanthology.org/2024.acl-long.749/",
    doi = "10.18653/v1/2024.acl-long.749",
    pages = "13885--13906"
}

@inproceedings{algayres-etal-2025-longtail,
    title = "{L}ong{T}ail-Swap: benchmarking language models' abilities on rare words",
    author = "Algayres, Robin  and
      Saint-James, Charles-{\'E}ric  and
      Luthra, Mahi  and
      Shen, Jiayi  and
      Benchekroun, Youssef  and
      Lin, Dongyan  and
      Moritz, Rashel  and
      Pino, Juan  and
      Dupoux, Emmanuel",
    editor = "Christodoulopoulos, Christos  and
      Chakraborty, Tanmoy  and
      Rose, Carolyn  and
      Peng, Violet",
    booktitle = "Findings of the {A}ssociation for {C}omputational {L}inguistics: {EMNLP} 2025",
    month = nov,
    year = "2025",
    address = "Suzhou, China",
    publisher = "Association for Computational Linguistics",
    url = "https://aclanthology.org/2025.findings-emnlp.601/",
    doi = "10.18653/v1/2025.findings-emnlp.601",
    pages = "11231--11251",
    ISBN = "979-8-89176-335-7"
}

@inproceedings{baes-etal-2025-lsc,
    title = "{LSC}-Eval: A General Framework to Evaluate Methods for Assessing Dimensions of Lexical Semantic Change Using {LLM}-Generated Synthetic Data",
    author = "Baes, Naomi  and
      Merx, Raphael  and
      Haslam, Nick  and
      Vylomova, Ekaterina  and
      Dubossarsky, Haim",
    editor = "Che, Wanxiang  and
      Nabende, Joyce  and
      Shutova, Ekaterina  and
      Pilehvar, Mohammad Taher",
    booktitle = "Findings of the {A}ssociation for {C}omputational {L}inguistics: {ACL} 2025",
    month = jul,
    year = "2025",
    address = "Vienna, Austria",
    publisher = "Association for Computational Linguistics",
    url = "https://aclanthology.org/2025.findings-acl.570/",
    doi = "10.18653/v1/2025.findings-acl.570",
    pages = "10905--10939",
    ISBN = "979-8-89176-256-5"
}

@article{
doi:10.1073/pnas.0707835105,
author = {Simon Kirby  and Hannah Cornish  and Kenny Smith },
title = {Cumulative cultural evolution in the laboratory: An experimental approach to the origins of structure in human language},
journal = {Proceedings of the National Academy of Sciences},
volume = {105},
number = {31},
pages = {10681-10686},
year = {2008},
doi = {10.1073/pnas.0707835105},
URL = {https://www.pnas.org/doi/abs/10.1073/pnas.0707835105},
eprint = {https://www.pnas.org/doi/pdf/10.1073/pnas.0707835105}}

@inproceedings{NIPS2017_70222949,
 author = {Havrylov, Serhii and Titov, Ivan},
 booktitle = {Advances in Neural Information Processing Systems},
 editor = {I. Guyon and U. Von Luxburg and S. Bengio and H. Wallach and R. Fergus and S. Vishwanathan and R. Garnett},
 pages = {},
 publisher = {Curran Associates, Inc.},
 title = {Emergence of Language with Multi-agent Games: Learning to Communicate with Sequences of Symbols},
 url = {https://proceedings.neurips.cc/paper_files/paper/2017/file/70222949cc0db89ab32c9969754d4758-Paper.pdf},
 volume = {30},
 year = {2017}
}

@article{Zhang_Hamilton_Danescu-Niculescu-Mizil_Jurafsky_Leskovec_2017, 
title={Community Identity and User Engagement in a Multi-Community Landscape}, 
volume={11}, 
url={https://ojs.aaai.org/index.php/ICWSM/article/view/14904}, 
DOI={10.1609/icwsm.v11i1.14904}, 
abstractNote={ &amp;lt;p&amp;gt; A community’s identity defines and shapes its internal dynamics. Our current understanding of this interplay is mostly limited to glimpses gathered from isolated studies of individual communities. In this work we provide a systematic exploration of the nature of this relation across a wide variety of online communities. To this end we introduce a quantitative, language-based typology reflecting two key aspects of a community’s identity: how distinctive, and how temporally dynamic it is. By mapping almost 300 Reddit communities into the landscape induced by this typology, we reveal regularities in how patterns of user engagement vary with the characteristics of a community. Our results suggest that the way new and existing users engage with a community depends strongly and systematically on the nature of the collective identity it fosters, in ways that are highly consequential to community maintainers. For example, communities with distinctive and highly dynamic identities are more likely to retain their users. However, such niche communities also exhibit much larger acculturation gaps between existing users and newcomers, which potentially hinder the integration of the latter. More generally, our methodology reveals differences in how various social phenomena manifest across communities, and shows that organizing the multi-community landscape can lead to a better understanding of the systematic nature of this diversity. &amp;lt;/p&amp;gt; }, 
number={1}, 
journal={Proceedings of the International AAAI Conference on Web and Social Media}, 
author={Zhang, Justine and Hamilton, William and Danescu-Niculescu-Mizil, Cristian and Jurafsky, Dan and Leskovec, Jure}, 
year={2017}, 
month={May}, 
pages={377–386} 
}

@inproceedings{
hu2022lora,
title={Lo{RA}: Low-Rank Adaptation of Large Language Models},
author={Edward J Hu and Yelong Shen and Phillip Wallis and Zeyuan Allen-Zhu and Yuanzhi Li and Shean Wang and Lu Wang and Weizhu Chen},
booktitle={International Conference on Learning Representations},
year={2022},
url={https://openreview.net/forum?id=nZeVKeeFYf9}
}

@inproceedings{tang-etal-2025-synthesizing,
    title = "Synthesizing Post-Training Data for {LLM}s through Multi-Agent Simulation",
    author = "Tang, Shuo  and
      Pang, Xianghe  and
      Liu, Zexi  and
      Tang, Bohan  and
      Ye, Rui  and
      Jin, Tian  and
      Dong, Xiaowen  and
      Wang, Yanfeng  and
      Chen, Siheng",
    editor = "Che, Wanxiang  and
      Nabende, Joyce  and
      Shutova, Ekaterina  and
      Pilehvar, Mohammad Taher",
    booktitle = "Proceedings of the 63rd Annual Meeting of the {A}ssociation for {C}omputational {L}inguistics (Volume 1: Long Papers)",
    month = jul,
    year = "2025",
    address = "Vienna, Austria",
    publisher = "Association for Computational Linguistics",
    url = "https://aclanthology.org/2025.acl-long.1136/",
    doi = "10.18653/v1/2025.acl-long.1136",
    pages = "23306--23335",
    ISBN = "979-8-89176-251-0"
}

@inproceedings{
Zhang2020BERTScore,
title={BERTScore: Evaluating Text Generation with BERT},
author={Tianyi Zhang and Varsha Kishore and Felix Wu and Kilian Q. Weinberger and Yoav Artzi},
booktitle={International Conference on Learning Representations},
year={2020},
url={https://openreview.net/forum?id=SkeHuCVFDr}
}

@inproceedings{de-kock-etal-2026-iykyk,
    title = "{IYKYK}: Using language models to decode extremist cryptolects",
    author = "de Kock, Christine  and
      Riabi, Arij  and
      Talat, Zeerak  and
      Schlichtkrull, Michael Sejr  and
      Madhyastha, Pranava  and
      Hovy, Eduard",
    editor = "Demberg, Vera  and
      Inui, Kentaro  and
      Marquez, Llu{\'i}s",
    booktitle = "Proceedings of the 19th Conference of the {E}uropean Chapter of the {A}ssociation for {C}omputational {L}inguistics (Volume 1: Long Papers)",
    month = mar,
    year = "2026",
    address = "Rabat, Morocco",
    publisher = "Association for Computational Linguistics",
    url = "https://aclanthology.org/2026.eacl-long.393/",
    doi = "10.18653/v1/2026.eacl-long.393",
    pages = "8393--8409",
    ISBN = "979-8-89176-380-7"
}

@misc{grattafiori2024llama3herdmodels,
      title={The Llama 3 Herd of Models}, 
      author={Aaron Grattafiori and Abhimanyu Dubey and Abhinav Jauhri and Abhinav Pandey and Abhishek Kadian and Ahmad Al-Dahle and Aiesha Letman and Akhil Mathur and Alan Schelten and Alex Vaughan and Amy Yang and Angela Fan and Anirudh Goyal and Anthony Hartshorn and Aobo Yang and Archi Mitra and Archie Sravankumar and Artem Korenev and Arthur Hinsvark and Arun Rao and Aston Zhang and Aurelien Rodriguez and Austen Gregerson and Ava Spataru and Baptiste Roziere and Bethany Biron and Binh Tang and Bobbie Chern and Charlotte Caucheteux and Chaya Nayak and Chloe Bi and Chris Marra and Chris McConnell and Christian Keller and Christophe Touret and Chunyang Wu and Corinne Wong and Cristian Canton Ferrer and Cyrus Nikolaidis and Damien Allonsius and Daniel Song and Danielle Pintz and Danny Livshits and Danny Wyatt and David Esiobu and Dhruv Choudhary and Dhruv Mahajan and Diego Garcia-Olano and Diego Perino and Dieuwke Hupkes and Egor Lakomkin and Ehab AlBadawy and Elina Lobanova and Emily Dinan and Eric Michael Smith and Filip Radenovic and Francisco Guzmán and Frank Zhang and Gabriel Synnaeve and Gabrielle Lee and Georgia Lewis Anderson and Govind Thattai and Graeme Nail and Gregoire Mialon and Guan Pang and Guillem Cucurell and Hailey Nguyen and Hannah Korevaar and Hu Xu and Hugo Touvron and Iliyan Zarov and Imanol Arrieta Ibarra and Isabel Kloumann and Ishan Misra and Ivan Evtimov and Jack Zhang and Jade Copet and Jaewon Lee and Jan Geffert and Jana Vranes and Jason Park and Jay Mahadeokar and Jeet Shah and Jelmer van der Linde and Jennifer Billock and Jenny Hong and Jenya Lee and Jeremy Fu and Jianfeng Chi and Jianyu Huang and Jiawen Liu and Jie Wang and Jiecao Yu and Joanna Bitton and Joe Spisak and Jongsoo Park and Joseph Rocca and Joshua Johnstun and Joshua Saxe and Junteng Jia and Kalyan Vasuden Alwala and Karthik Prasad and Kartikeya Upasani and Kate Plawiak and Ke Li and Kenneth Heafield and Kevin Stone and Khalid El-Arini and Krithika Iyer and Kshitiz Malik and Kuenley Chiu and Kunal Bhalla and Kushal Lakhotia and Lauren Rantala-Yeary and Laurens van der Maaten and Lawrence Chen and Liang Tan and Liz Jenkins and Louis Martin and Lovish Madaan and Lubo Malo and Lukas Blecher and Lukas Landzaat and Luke de Oliveira and Madeline Muzzi and Mahesh Pasupuleti and Mannat Singh and Manohar Paluri and Marcin Kardas and Maria Tsimpoukelli and Mathew Oldham and Mathieu Rita and Maya Pavlova and Melanie Kambadur and Mike Lewis and Min Si and Mitesh Kumar Singh and Mona Hassan and Naman Goyal and Narjes Torabi and Nikolay Bashlykov and Nikolay Bogoychev and Niladri Chatterji and Ning Zhang and Olivier Duchenne and Onur Çelebi and Patrick Alrassy and Pengchuan Zhang and Pengwei Li and Petar Vasic and Peter Weng and Prajjwal Bhargava and Pratik Dubal and Praveen Krishnan and Punit Singh Koura and Puxin Xu and Qing He and Qingxiao Dong and Ragavan Srinivasan and Raj Ganapathy and Ramon Calderer and Ricardo Silveira Cabral and Robert Stojnic and Roberta Raileanu and Rohan Maheswari and Rohit Girdhar and Rohit Patel and Romain Sauvestre and Ronnie Polidoro and Roshan Sumbaly and Ross Taylor and Ruan Silva and Rui Hou and Rui Wang and Saghar Hosseini and Sahana Chennabasappa and Sanjay Singh and Sean Bell and Seohyun Sonia Kim and Sergey Edunov and Shaoliang Nie and Sharan Narang and Sharath Raparthy and Sheng Shen and Shengye Wan and Shruti Bhosale and Shun Zhang and Simon Vandenhende and Soumya Batra and Spencer Whitman and Sten Sootla and Stephane Collot and Suchin Gururangan and Sydney Borodinsky and Tamar Herman and Tara Fowler and Tarek Sheasha and Thomas Georgiou and Thomas Scialom and Tobias Speckbacher and Todor Mihaylov and Tong Xiao and Ujjwal Karn and Vedanuj Goswami and Vibhor Gupta and Vignesh Ramanathan and Viktor Kerkez and Vincent Gonguet and Virginie Do and Vish Vogeti and Vítor Albiero and Vladan Petrovic and Weiwei Chu and Wenhan Xiong and Wenyin Fu and Whitney Meers and Xavier Martinet and Xiaodong Wang and Xiaofang Wang and Xiaoqing Ellen Tan and Xide Xia and Xinfeng Xie and Xuchao Jia and Xuewei Wang and Yaelle Goldschlag and Yashesh Gaur and Yasmine Babaei and Yi Wen and Yiwen Song and Yuchen Zhang and Yue Li and Yuning Mao and Zacharie Delpierre Coudert and Zheng Yan and Zhengxing Chen and Zoe Papakipos and Aaditya Singh and Aayushi Srivastava and Abha Jain and Adam Kelsey and Adam Shajnfeld and Adithya Gangidi and Adolfo Victoria and Ahuva Goldstand and Ajay Menon and Ajay Sharma and Alex Boesenberg and Alexei Baevski and Allie Feinstein and Amanda Kallet and Amit Sangani and Amos Teo and Anam Yunus and Andrei Lupu and Andres Alvarado and Andrew Caples and Andrew Gu and Andrew Ho and Andrew Poulton and Andrew Ryan and Ankit Ramchandani and Annie Dong and Annie Franco and Anuj Goyal and Aparajita Saraf and Arkabandhu Chowdhury and Ashley Gabriel and Ashwin Bharambe and Assaf Eisenman and Azadeh Yazdan and Beau James and Ben Maurer and Benjamin Leonhardi and Bernie Huang and Beth Loyd and Beto De Paola and Bhargavi Paranjape and Bing Liu and Bo Wu and Boyu Ni and Braden Hancock and Bram Wasti and Brandon Spence and Brani Stojkovic and Brian Gamido and Britt Montalvo and Carl Parker and Carly Burton and Catalina Mejia and Ce Liu and Changhan Wang and Changkyu Kim and Chao Zhou and Chester Hu and Ching-Hsiang Chu and Chris Cai and Chris Tindal and Christoph Feichtenhofer and Cynthia Gao and Damon Civin and Dana Beaty and Daniel Kreymer and Daniel Li and David Adkins and David Xu and Davide Testuggine and Delia David and Devi Parikh and Diana Liskovich and Didem Foss and Dingkang Wang and Duc Le and Dustin Holland and Edward Dowling and Eissa Jamil and Elaine Montgomery and Eleonora Presani and Emily Hahn and Emily Wood and Eric-Tuan Le and Erik Brinkman and Esteban Arcaute and Evan Dunbar and Evan Smothers and Fei Sun and Felix Kreuk and Feng Tian and Filippos Kokkinos and Firat Ozgenel and Francesco Caggioni and Frank Kanayet and Frank Seide and Gabriela Medina Florez and Gabriella Schwarz and Gada Badeer and Georgia Swee and Gil Halpern and Grant Herman and Grigory Sizov and Guangyi and Zhang and Guna Lakshminarayanan and Hakan Inan and Hamid Shojanazeri and Han Zou and Hannah Wang and Hanwen Zha and Haroun Habeeb and Harrison Rudolph and Helen Suk and Henry Aspegren and Hunter Goldman and Hongyuan Zhan and Ibrahim Damlaj and Igor Molybog and Igor Tufanov and Ilias Leontiadis and Irina-Elena Veliche and Itai Gat and Jake Weissman and James Geboski and James Kohli and Janice Lam and Japhet Asher and Jean-Baptiste Gaya and Jeff Marcus and Jeff Tang and Jennifer Chan and Jenny Zhen and Jeremy Reizenstein and Jeremy Teboul and Jessica Zhong and Jian Jin and Jingyi Yang and Joe Cummings and Jon Carvill and Jon Shepard and Jonathan McPhie and Jonathan Torres and Josh Ginsburg and Junjie Wang and Kai Wu and Kam Hou U and Karan Saxena and Kartikay Khandelwal and Katayoun Zand and Kathy Matosich and Kaushik Veeraraghavan and Kelly Michelena and Keqian Li and Kiran Jagadeesh and Kun Huang and Kunal Chawla and Kyle Huang and Lailin Chen and Lakshya Garg and Lavender A and Leandro Silva and Lee Bell and Lei Zhang and Liangpeng Guo and Licheng Yu and Liron Moshkovich and Luca Wehrstedt and Madian Khabsa and Manav Avalani and Manish Bhatt and Martynas Mankus and Matan Hasson and Matthew Lennie and Matthias Reso and Maxim Groshev and Maxim Naumov and Maya Lathi and Meghan Keneally and Miao Liu and Michael L. Seltzer and Michal Valko and Michelle Restrepo and Mihir Patel and Mik Vyatskov and Mikayel Samvelyan and Mike Clark and Mike Macey and Mike Wang and Miquel Jubert Hermoso and Mo Metanat and Mohammad Rastegari and Munish Bansal and Nandhini Santhanam and Natascha Parks and Natasha White and Navyata Bawa and Nayan Singhal and Nick Egebo and Nicolas Usunier and Nikhil Mehta and Nikolay Pavlovich Laptev and Ning Dong and Norman Cheng and Oleg Chernoguz and Olivia Hart and Omkar Salpekar and Ozlem Kalinli and Parkin Kent and Parth Parekh and Paul Saab and Pavan Balaji and Pedro Rittner and Philip Bontrager and Pierre Roux and Piotr Dollar and Polina Zvyagina and Prashant Ratanchandani and Pritish Yuvraj and Qian Liang and Rachad Alao and Rachel Rodriguez and Rafi Ayub and Raghotham Murthy and Raghu Nayani and Rahul Mitra and Rangaprabhu Parthasarathy and Raymond Li and Rebekkah Hogan and Robin Battey and Rocky Wang and Russ Howes and Ruty Rinott and Sachin Mehta and Sachin Siby and Sai Jayesh Bondu and Samyak Datta and Sara Chugh and Sara Hunt and Sargun Dhillon and Sasha Sidorov and Satadru Pan and Saurabh Mahajan and Saurabh Verma and Seiji Yamamoto and Sharadh Ramaswamy and Shaun Lindsay and Shaun Lindsay and Sheng Feng and Shenghao Lin and Shengxin Cindy Zha and Shishir Patil and Shiva Shankar and Shuqiang Zhang and Shuqiang Zhang and Sinong Wang and Sneha Agarwal and Soji Sajuyigbe and Soumith Chintala and Stephanie Max and Stephen Chen and Steve Kehoe and Steve Satterfield and Sudarshan Govindaprasad and Sumit Gupta and Summer Deng and Sungmin Cho and Sunny Virk and Suraj Subramanian and Sy Choudhury and Sydney Goldman and Tal Remez and Tamar Glaser and Tamara Best and Thilo Koehler and Thomas Robinson and Tianhe Li and Tianjun Zhang and Tim Matthews and Timothy Chou and Tzook Shaked and Varun Vontimitta and Victoria Ajayi and Victoria Montanez and Vijai Mohan and Vinay Satish Kumar and Vishal Mangla and Vlad Ionescu and Vlad Poenaru and Vlad Tiberiu Mihailescu and Vladimir Ivanov and Wei Li and Wenchen Wang and Wenwen Jiang and Wes Bouaziz and Will Constable and Xiaocheng Tang and Xiaojian Wu and Xiaolan Wang and Xilun Wu and Xinbo Gao and Yaniv Kleinman and Yanjun Chen and Ye Hu and Ye Jia and Ye Qi and Yenda Li and Yilin Zhang and Ying Zhang and Yossi Adi and Youngjin Nam and Yu and Wang and Yu Zhao and Yuchen Hao and Yundi Qian and Yunlu Li and Yuzi He and Zach Rait and Zachary DeVito and Zef Rosnbrick and Zhaoduo Wen and Zhenyu Yang and Zhiwei Zhao and Zhiyu Ma},
      year={2024},
      eprint={2407.21783},
      archivePrefix={arXiv},
      primaryClass={cs.AI},
      url={https://arxiv.org/abs/2407.21783}, 
}

@misc{yang2025qwen3technicalreport,
      title={Qwen3 Technical Report}, 
      author={An Yang and Anfeng Li and Baosong Yang and Beichen Zhang and Binyuan Hui and Bo Zheng and Bowen Yu and Chang Gao and Chengen Huang and Chenxu Lv and Chujie Zheng and Dayiheng Liu and Fan Zhou and Fei Huang and Feng Hu and Hao Ge and Haoran Wei and Huan Lin and Jialong Tang and Jian Yang and Jianhong Tu and Jianwei Zhang and Jianxin Yang and Jiaxi Yang and Jing Zhou and Jingren Zhou and Junyang Lin and Kai Dang and Keqin Bao and Kexin Yang and Le Yu and Lianghao Deng and Mei Li and Mingfeng Xue and Mingze Li and Pei Zhang and Peng Wang and Qin Zhu and Rui Men and Ruize Gao and Shixuan Liu and Shuang Luo and Tianhao Li and Tianyi Tang and Wenbiao Yin and Xingzhang Ren and Xinyu Wang and Xinyu Zhang and Xuancheng Ren and Yang Fan and Yang Su and Yichang Zhang and Yinger Zhang and Yu Wan and Yuqiong Liu and Zekun Wang and Zeyu Cui and Zhenru Zhang and Zhipeng Zhou and Zihan Qiu},
      year={2025},
      eprint={2505.09388},
      archivePrefix={arXiv},
      primaryClass={cs.CL},
      url={https://arxiv.org/abs/2505.09388}, 
}

@inproceedings{ICLR2025_aef75887,
 author = {Kaplan, Guy and Oren, Matanel and Reif, Yuval and Schwartz, Roy},
 booktitle = {International Conference on Learning Representations},
 editor = {Y. Yue and A. Garg and N. Peng and F. Sha and R. Yu},
 pages = {70068--70092},
 title = {From Tokens to Words: On the Inner Lexicon of LLMs},
 url = {https://proceedings.iclr.cc/paper_files/paper/2025/file/aef75887979ae1287b5deb54a1e3cbda-Paper-Conference.pdf},
 volume = {2025},
 year = {2025}
}

@inproceedings{meconi-etal-2025-large,
    title = "Do Large Language Models Understand Word Senses?",
    author = "Meconi, Domenico  and
      Stirpe, Simone  and
      Martelli, Federico  and
      Lavalle, Leonardo  and
      Navigli, Roberto",
    editor = "Christodoulopoulos, Christos  and
      Chakraborty, Tanmoy  and
      Rose, Carolyn  and
      Peng, Violet",
    booktitle = "Proceedings of the 2025 Conference on Empirical Methods in Natural Language Processing",
    month = nov,
    year = "2025",
    address = "Suzhou, China",
    publisher = "Association for Computational Linguistics",
    url = "https://aclanthology.org/2025.emnlp-main.1720/",
    doi = "10.18653/v1/2025.emnlp-main.1720",
    pages = "33897--33916",
    ISBN = "979-8-89176-332-6"
}

@article{Navigli_2026, 
title={Is Word Sense Disambiguation Dead in the LLM Era?}, 
volume={40}, 
url={https://ojs.aaai.org/index.php/AAAI/article/view/41331}, 
DOI={10.1609/aaai.v40i46.41331}, 
abstractNote={Word Sense Disambiguation (WSD) has been a central challenge since the earliest proposals for Machine Translation (MT), most famously Weaver’s 1949 memorandum. Classical systems treated WSD as an explicit task, grounded in lexical resources and annotated data. Recently, however, Large Language Models (LLMs) have blurred the boundary between disambiguation and general language understanding, leading some to suggest that WSD might be obsolete. This paper surveys the role of WSD in the LLM era, drawing on recent studies of encoder-based sense separation and disambiguation, and decoder-based definition selection and generation, as well as multilingual evaluation. Closed-source instruction-tuned LLMs now achieve performance comparable to specialized WSD systems, yet systematic weaknesses remain: non-predominant senses are often misclassified and disambiguation biases in MT persist. We argue that WSD is not &amp;quot;dead&amp;quot; but redefined as a diagnostic lens for assessing lexical-semantic competence, robustness, and interpretability in LLMs.}, 
number={46}, 
journal={Proceedings of the AAAI Conference on Artificial Intelligence}, 
author={Navigli, Roberto}, 
year={2026}, 
month={Mar.}, 
pages={39753–39762} 
}

@article{10.1145/219717.219748,
author = {Miller, George A.},
title = {WordNet: a lexical database for English},
year = {1995},
issue_date = {Nov. 1995},
publisher = {Association for Computing Machinery},
address = {New York, NY, USA},
volume = {38},
number = {11},
issn = {0001-0782},
url = {https://doi.org/10.1145/219717.219748},
doi = {10.1145/219717.219748},
journal = {Commun. ACM},
month = nov,
pages = {39–41},
numpages = {3}
}

@inproceedings{NEURIPS2024_3eec719a,
 author = {Deng, Hexuan and Jiao, Wenxiang and Liu, Xuebo and Zhang, Min and Tu, Zhaopeng},
 booktitle = {Advances in Neural Information Processing Systems},
 doi = {10.52202/079017-1128},
 editor = {A. Globerson and L. Mackey and D. Belgrave and A. Fan and U. Paquet and J. Tomczak and C. Zhang},
 pages = {35760--35795},
 publisher = {Curran Associates, Inc.},
 title = {NewTerm: Benchmarking Real-Time New Terms for Large Language Models with Annual Updates},
 url = {https://proceedings.neurips.cc/paper_files/paper/2024/file/3eec719ab86712d32b065c5977f94ad0-Paper-Datasets_and_Benchmarks_Track.pdf},
 volume = {37},
 year = {2024}
}

@article{
boldt2024a,
title={A Review of the Applications of Deep Learning-Based Emergent Communication},
author={Brendon Boldt and David R Mortensen},
journal={Transactions on Machine Learning Research},
issn={2835-8856},
year={2024},
url={https://openreview.net/forum?id=jesKcQxQ7j},
note={}
}

@book{Lewis1969,
	author = {David Lewis},
	editor = {},
	title = {Convention: A Philosophical Study},
	year = {1969}
}

@inproceedings{zhu-jurgens-2021-structure,
    title = "The structure of online social networks modulates the rate of lexical change",
    author = "Zhu, Jian  and
      Jurgens, David",
    editor = "Toutanova, Kristina  and
      Rumshisky, Anna  and
      Zettlemoyer, Luke  and
      Hakkani-Tur, Dilek  and
      Beltagy, Iz  and
      Bethard, Steven  and
      Cotterell, Ryan  and
      Chakraborty, Tanmoy  and
      Zhou, Yichao",
    booktitle = "Proceedings of the 2021 Conference of the {N}orth {A}merican Chapter of the {A}ssociation for {C}omputational {L}inguistics: Human Language Technologies",
    month = jun,
    year = "2021",
    address = "Online",
    publisher = "Association for Computational Linguistics",
    url = "https://aclanthology.org/2021.naacl-main.178/",
    doi = "10.18653/v1/2021.naacl-main.178",
    pages = "2201--2218"
}

@inproceedings{wang-etal-2025-word,
    title = "Word Form Matters: {LLM}s' Semantic Reconstruction under Typoglycemia",
    author = "Wang, Chenxi  and
      Gu, Tianle  and
      Wei, Zhongyu  and
      Gao, Lang  and
      Song, Zirui  and
      Chen, Xiuying",
    editor = "Che, Wanxiang  and
      Nabende, Joyce  and
      Shutova, Ekaterina  and
      Pilehvar, Mohammad Taher",
    booktitle = "Findings of the {A}ssociation for {C}omputational {L}inguistics: {ACL} 2025",
    month = jul,
    year = "2025",
    address = "Vienna, Austria",
    publisher = "Association for Computational Linguistics",
    url = "https://aclanthology.org/2025.findings-acl.866/",
    doi = "10.18653/v1/2025.findings-acl.866",
    pages = "16870--16885",
    ISBN = "979-8-89176-256-5"
}

@inproceedings{derczynski-etal-2017-results,
    title = "Results of the {WNUT}2017 Shared Task on Novel and Emerging Entity Recognition",
    author = "Derczynski, Leon  and
      Nichols, Eric  and
      van Erp, Marieke  and
      Limsopatham, Nut",
    editor = "Derczynski, Leon  and
      Xu, Wei  and
      Ritter, Alan  and
      Baldwin, Tim",
    booktitle = "Proceedings of the 3rd Workshop on Noisy User-generated Text",
    month = sep,
    year = "2017",
    address = "Copenhagen, Denmark",
    publisher = "Association for Computational Linguistics",
    url = "https://aclanthology.org/W17-4418/",
    doi = "10.18653/v1/W17-4418",
    pages = "140--147"
}

@inproceedings{ICLR2026_033f2b82,
 author = {Zawalski, Michał  and Boubdir, Meriem and Bałazy, Klaudia and Nushi, Besmira and Ribalta, Pablo},
 booktitle = {International Conference on Learning Representations},
 editor = {C. Vondrick and B. Hariharan and C. Raffel and L. Pinto and D. Yang and A. Faust},
 pages = {1337--1371},
 title = {Detecting Data Contamination in LLMs via In-Context Learning},
 url = {https://proceedings.iclr.cc/paper_files/paper/2026/file/033f2b82bf0f35add31a88d76f041f58-Paper-Conference.pdf},
 volume = {2026},
 year = {2026}
}

@article{Baumgartner_Zannettou_Keegan_Squire_Blackburn_2020, 
title={The Pushshift Reddit Dataset}, volume={14}, url={https://ojs.aaai.org/index.php/ICWSM/article/view/7347}, 
DOI={10.1609/icwsm.v14i1.7347}, 
abstractNote={&amp;lt;p&amp;gt;Social media data has become crucial to the advancement of scientific understanding. However, even though it has become ubiquitous, just collecting large-scale social media data involves a high degree of engineering skill set and computational resources. In fact, research is often times gated by data engineering problems that must be overcome before analysis can proceed. This has resulted recognition of datasets as meaningful research contributions in and of themselves.&amp;lt;/p&amp;gt;&amp;lt;p&amp;gt;Reddit, the so called “front page of the Internet,” in particular has been the subject of numerous scientific studies. Although Reddit is relatively open to data acquisition compared to social media platforms like Facebook and Twitter, the technical barriers to acquisition still remain. Thus, Reddit’s millions of subreddits, hundreds of millions of users, and billions of comments are at the same time relatively accessible, but time consuming to collect and analyze systematically.&amp;lt;/p&amp;gt;&amp;lt;p&amp;gt;In this paper, we present the Pushshift Reddit dataset. Pushshift is a social media data collection, analysis, and archiving platform that since 2015 has collected Reddit data and made it available to researchers. Pushshift’s Reddit dataset is updated in real-time, and includes historical data back to Reddit’s inception. In addition to monthly dumps, Pushshift provides computational tools to aid in searching, aggregating, and performing exploratory analysis on the entirety of the dataset. The Pushshift Reddit dataset makes it possible for social media researchers to reduce time spent in the data collection, cleaning, and storage phases of their projects.&amp;lt;/p&amp;gt;}, 
number={1}, 
journal={Proceedings of the International AAAI Conference on Web and Social Media}, 
author={Baumgartner, Jason and Zannettou, Savvas and Keegan, Brian and Squire, Megan and Blackburn, Jeremy}, 
year={2020}, 
month={May}, 
pages={830–839} 
}

@inproceedings{grave-etal-2018-learning,
    title = "Learning Word Vectors for 157 Languages",
    author = "Grave, Edouard  and
      Bojanowski, Piotr  and
      Gupta, Prakhar  and
      Joulin, Armand  and
      Mikolov, Tomas",
    editor = "Calzolari, Nicoletta  and
      Choukri, Khalid  and
      Cieri, Christopher  and
      Declerck, Thierry  and
      Goggi, Sara  and
      Hasida, Koiti  and
      Isahara, Hitoshi  and
      Maegaard, Bente  and
      Mariani, Joseph  and
      Mazo, H{\'e}l{\`e}ne  and
      Moreno, Asuncion  and
      Odijk, Jan  and
      Piperidis, Stelios  and
      Tokunaga, Takenobu",
    booktitle = "Proceedings of the Eleventh International Conference on Language Resources and Evaluation ({LREC} 2018)",
    month = may,
    year = "2018",
    address = "Miyazaki, Japan",
    publisher = "European Language Resources Association (ELRA)",
    url = "https://aclanthology.org/L18-1550/"
}

@inproceedings{ICLR2026_618c95f4,
 author = {Shenfeld, Idan and Pari, Jyothish and Agrawal, Pulkit},
 booktitle = {International Conference on Learning Representations},
 editor = {C. Vondrick and B. Hariharan and C. Raffel and L. Pinto and D. Yang and A. Faust},
 pages = {59839--59864},
 title = {RL\textquotesingle s Razor: Why Online Reinforcement Learning Forgets Less},
 url = {https://proceedings.iclr.cc/paper_files/paper/2026/file/618c95f4557c15b253fb0e6f548ea0c0-Paper-Conference.pdf},
 volume = {2026},
 year = {2026}
}

\newpage
\appendix
\section{Training and Inference Details}
\label[appendix]{app:training_details}
All models are trained with LoRA on both attention and FFN modules, with hyperparameter $r$ and $\alpha$ set to 32. Models are trained for 3 epochs with batch size 1 and gradient accumulation steps of 16, leading to an effective batch size of 16. The learning rate for model training is 1e-5, and the optimiser is AdamW. For supervised fine-tuning, the training loss is computed on the assistant turns only. The maximum sequence length is set to 128,000. For model inference, model sampling is enabled with temperature set to 0.6. The maximum tokens to generate is set to 512. All experiments are conducted on A100 GPUs.

\section{Data Statistics}
\label[appendix]{app:data_statistics}
\cref{tab:data_statistics_reddit} shows the data statistics of the Reddit dataset introduced in \cref{subsec:simulation_setup}. \cref{tab:data_statistics_glossary} shows the data statistics of the in-group language glossary introduced in \cref{subsubsec:adaptation_setup_data}.

\begin{table}[h]
    \centering
    \footnotesize
    \begin{tabular}{lcc}
        \toprule
        \textbf{Data}   & \textbf{Instances} & \textbf{Subreddits}\\
        \midrule
        Training Set    & 61,705,859	     & 305,807     \\
        Validation Set  & 30,853,633	     & 227,222     \\
        Test Set        & 30,853,728	     & 227,756     \\
        \bottomrule
    \end{tabular}
    \caption{Data statistics of the Reddit dataset.}
    \label{tab:data_statistics_reddit}
\end{table}

\begin{table}[h]
    \centering
    \footnotesize
    \begin{tabular}{lcc}
        \toprule
        \textbf{Data}   & \textbf{Instances} & \textbf{Subreddits}\\
        \midrule
        Validation Set  & 1,060	             & 50          \\
        Test Set        & 1,081	             & 50          \\
        Holdout Set    & 279                & 7            \\
        \bottomrule
    \end{tabular}
    \caption{Data statistics of the in-group language glossary.}
    \label{tab:data_statistics_glossary}
\end{table}

\section{Results on the Validation Set and Holdout Set}
These results are shown in \cref{tab:results_main_adaptation_validation_set} and \cref{tab:results_main_adaptation_heldout_set}.

\label[appendix]{app:results}
\begin{table*}[t!]
    \centering
    \resizebox{\textwidth}{!}{
    \begin{tabular}{lcccccccc}
        \toprule
        \multirow{2}{*}{\textbf{Model}} & \multicolumn{3}{c}{\textbf{Explanation (BERTScore)}} & \multicolumn{3}{c}{\textbf{Explanation (LLM-as-a-judge)}}& \textbf{WSD}\\
        \cmidrule(lr){2-4} \cmidrule(lr){5-7} \cmidrule(lr){8-8}
        &\textbf{Precision $\uparrow$} &\textbf{Recall $\uparrow$} &\textbf{F1 $\uparrow$} & \textbf{Good $\uparrow$} & \textbf{Bad $\downarrow$} & \textbf{Borderline $\downarrow$} & \textbf{F1 $\uparrow$} \\
        \midrule
        \textbf{\textit{Gemini-3-Flash-preview}}& $0.04\pm0.00$	& $0.28\pm0.00$	& $0.15\pm0.01$	& $52.77\pm1.23$	& $6.45\pm0.81$	& $40.79\pm0.44$	& $0.96\pm0.00$ \\
        \midrule
        \multicolumn{2}{l}{\textbf{\textit{Llama-3.1-8B-Instruct}}} \\
        Base Model              & $-0.20\pm0.00$ & $0.16\pm0.00$ & $-0.03\pm0.01 $ & $34.44\pm0.98 $ & $\mathbf{13.52\pm0.64} $ & $52.04\pm1.61 $ & $0.88\pm0.00 $ \\
        + FT (Contexts)         & $-0.14\pm0.01$ & $0.18\pm0.01$ & $0.02\pm0.00 $ & $32.14\pm1.25 $ & $18.61\pm0.14 $ & $49.24\pm1.23 $ & $0.85\pm0.01 $ \\
        + FT (Ours - Instruct)  & $\mathbf{0.05\pm0.01}$ & $\mathbf{0.20\pm0.01}$ & $\mathbf{0.12\pm0.00} $ & $37.99\pm0.92 $ & $21.95\pm1.23 $ & $40.06\pm2.15 $ & $\mathbf{0.90\pm0.00} $ \\
        + FT (Ours - Game)      & $0.03\pm0.02$ & $\mathbf{0.20\pm0.01}$ & $0.11\pm0.01 $ & $\mathbf{41.82\pm0.79} $ & $18.87\pm0.19 $ & $\mathbf{39.31\pm0.93} $ & $\mathbf{0.90\pm0.00} $ \\
        \bottomrule
    \end{tabular}						
    }
    \caption{Validation set results across three runs in fine-tuning LLMs using simulated data. FT indicates fine-tuned models.}
    \label{tab:results_main_adaptation_validation_set} 
\end{table*}

\begin{table*}[t]
    \centering
    \resizebox{\textwidth}{!}{
    \begin{tabular}{lcccccccc}
        \toprule
        \multirow{2}{*}{\textbf{Model}} & \multicolumn{3}{c}{\textbf{Explanation (BERTScore)}} & \multicolumn{3}{c}{\textbf{Explanation (LLM-as-a-judge)}}& \textbf{WSD}\\
        \cmidrule(lr){2-4} \cmidrule(lr){5-7} \cmidrule(lr){8-8}
        &\textbf{Precision $\uparrow$} &\textbf{Recall $\uparrow$} &\textbf{F1 $\uparrow$} & \textbf{Good $\uparrow$} & \textbf{Bad $\downarrow$} & \textbf{Borderline $\downarrow$} & \textbf{F1 $\uparrow$} \\
        \midrule 						
        \textbf{\textit{Gemini-3-Flash-preview}}& $-0.03\pm0.01 $ & $0.32\pm0.01 $ & $0.13\pm0.01 $ & $64.04\pm1.98 $ & $8.24\pm0.95 $ & $27.72\pm2.52 $ & $0.98\pm0.00 $\\
        \midrule
        \multicolumn{2}{l}{\textbf{\textit{Llama-3.1-8B-Instruct}}} \\
        Base Model              &$ -0.27\pm0.01	$ & $0.15\pm0.00	$ & $-0.07\pm0.01	$ & $47.79\pm0.75	$ & $\mathbf{17.56\pm1.08}	$ & $34.65\pm0.42	$ & $0.91 \pm0.00$ \\
        + FT (Contexts)         &$ -0.17\pm0.01	$ & $0.19\pm0.01	$ & $0.00\pm0.01	$ & $42.89\pm1.26	$ & $21.03\pm1.26	$ & $36.08\pm2.07	$ & $0.91 \pm0.01$ \\
        + FT (Ours - Instruct)  &$ \mathbf{0.02\pm0.02}	$ & $\mathbf{0.22\pm0.01}	$ & $\mathbf{0.12\pm0.01}	$ & $49.94\pm1.15	$ & $22.94\pm1.56	$ & $\mathbf{27.12\pm1.10}	$ & $\mathbf{0.93 \pm0.00}$ \\
        + FT (Ours - Game)      &$ -0.01\pm0.02	$ & $\mathbf{0.22\pm0.01}	$ & $0.10\pm0.02	$ & $\mathbf{52.09\pm2.10}	$ & $18.64\pm1.64	$ & $29.27\pm1.65	$ & $\mathbf{0.93 \pm0.00}$ \\
        \bottomrule
    \end{tabular}						
    }
    \caption{Holdout set results across three runs in fine-tuning LLMs using simulated data. FT indicates fine-tuned models.}
    \label{tab:results_main_adaptation_heldout_set} 
\end{table*}

\section{NER Annotation Details}
\label[appendix]{app:ner}
For each word, the annotator assigns either an NER tag or  ``O'' (\ie not a named entity). Cohen's kappa score between the primary annotator and an additional annotator on a subset of 50 words is 0.60, suggesting moderate agreement. Disagreements are resolved through discussion, and the annotations are updated to ensure consistency with similar cases in the dataset.

\section{Prompts}
\label[appendix]{app:prompts}
\cref{tab:prompt_generator} and \cref{tab:prompt_guesser} show the prompts for simulation introduced in \cref{sec:method}. \cref{tab:prompt_training} shows the task instruction for model adaptation introduced in \cref{subsec:adaptation}. \cref{tab:prompt_explanation_generation}, \cref{tab:prompt_explanation_generation_llm_judge}, and \cref{tab:prompt_wsd} show the prompts for evaluation tasks explanation generation and word sense disambiguation introduced in \cref{subsubsec:adaptation_evaluation_task_metrics}. \cref{tab:prompt_ner} shows the prompt for the evaluation task named entity recognition introduced in \cref{subsec:adaptation_results}.

\begin{table*}[h]
    \centering
    \footnotesize
    \begin{tabular}{p{0.95\linewidth}}
        \toprule
        \textbf{\textit{Prompting generator agent.}} \\
        \textbf{System Prompt:} \\
        You are a group member of an online community "\{community\}". You will be given a post from the community and a word; your task is to create a lexical innovation to express the word. Do not use the original form. \\ \\

        The linguistic conventions to create a lexical innovation are: \\
        (1) Compounding: create a new word by combining two existing words, e.g., combining "smart" and "phone" to form "smartphone". \\
        (2) Abbreviation: create a new word by abbreviation, e.g., abbreviating "thank you" into "ty". \\
        (3) Repurposing: repurpose an existing word to a different meaning, e.g., use "bug" to refer to "defect" in computer software. \\ \\
        
        Respond with the following format: \\
        Thinking: describe your thinking process. \\
        Answer: answer with the lexical innovation (only respond with one word). \\ \\
        
        \textbf{User Prompt:} \\
        The post is: \{post\} \\
        The word is: \{word\} \\
        \bottomrule
    \end{tabular}
    \caption{System prompt and user prompt for the generator agent in the simulation. \{community\}, \{post\}, and \{word\} will be replaced with the specific community name, post and word during the simulation.}
    \label{tab:prompt_generator}
\end{table*}

\begin{table*}[h]
    \centering
    \footnotesize
    \begin{tabular}{p{0.95\linewidth}}
        \toprule
        \textbf{\textit{Prompting guesser agent.}} \\
        \textbf{System Prompt:} \\
        You are a group member of an online community "\{community\}". You will be given a post from the community and a word that is innovated by another member in the community; your task is to come up with the most likely common English word that conveys the same meaning as the given word. \\ \\

        Respond with the following format: \\
        Thinking: describe your thinking process. \\
        Answer: answer with the word (only respond with one word). \\ \\
        
        \textbf{User Prompt:} \\
        The post is: \{post\} \\
        The word is: \{word\} \\
        \bottomrule
    \end{tabular}
    \caption{System prompt and user prompt for the guesser agent in the simulation. \{community\}, \{post\}, and \{word\} will be replaced with the specific community name, post and word during the simulation.}
    \label{tab:prompt_guesser}
\end{table*}

\begin{table*}[h]
    \centering
    \footnotesize
    \begin{tabular}{p{0.95\linewidth}}
        \toprule
        \textbf{User Prompt:} \\
        You will be given a term from a subreddit. Respond with a synonym of the term. \\ \\

        Term: \{term\} \\
        Subreddit: \{community\} \\ 
        Term usage example: \{context\} \\
        \bottomrule
    \end{tabular}
    \caption{Training instructions for model fine-tuning. \{community\}, \{context\}, and \{term\} will be replaced with the specific community name, context and term to construct training data.}
    \label{tab:prompt_training}
\end{table*}

\begin{table*}[h]
    \centering
    \footnotesize
    \begin{tabular}{p{0.95\linewidth}}
        \toprule
        \textbf{User Prompt:} \\
        Explain in your own words the meaning of the word "\{term\}" from subreddit "\{community\}". \\
        Example context: \{context\} \\ \\
        
        Below are some input-output examples: \\
        Input: \\
        Term: link \\
        Subreddit: zelda \\
        Output: \\
        Answer: the main character in the game of the legend of zelda. \\ \\
        
        Input: \\
        Term: transformer \\
        Subreddit: deeplearning \\
        Output: \\
        Answer: a specific deep learning model architecture, proposed in paper "attention is all you need". \\ \\
        
        Input: \\
        Term: wall \\
        Subreddit: gameofthrones \\
        Output: \\
        Answer: a colossal fortification along the border. \\
        \bottomrule
    \end{tabular}
    \caption{Prompt for the evaluation task explanation generation. \{community\}, \{context\}, and \{term\} will be replaced with the specific community name, context and term. The instruction is adapted from \citet{meconi-etal-2025-large}.}
    \label{tab:prompt_explanation_generation}
\end{table*}

\begin{table*}[h]
    \centering
    \footnotesize
    \begin{tabular}{p{0.95\linewidth}}
        \toprule
        \textbf{User Prompt:} \\
        Evaluate the quality of the explanation produced by the models for the target word. The evaluation result is: good, bad or borderline.  \\ \\
        
        Good is when the model-generated explanation aligns well with the given explanation. Bad is when the model-generated explanation misalign with the given explanation. Borderline is when the model-generated explanation grasps some extent of intended meaning, but is either imprecise or overly explain and included unmentioned details. \\ \\
        
        Target word: \{term\} \\
        Explanation: \{description\} \\
        Model-generated Explanation: \{model\_generation\} \\ \\
        
        Evaluation (only output good, bad or borderline): \\
        \bottomrule
    \end{tabular}
    \caption{Prompt of LLM-based evaluation for the evaluation task explanation generation. \{term\}, \{description\}, and \{model\_generation\} will be replaced with the specific term, description and model\_generation. The instruction is adapted from \citet{meconi-etal-2025-large}.}
    \label{tab:prompt_explanation_generation_llm_judge}
\end{table*}

\begin{table*}[h]
    \centering
    \footnotesize
    \begin{tabular}{p{0.95\linewidth}}
        \toprule
        \textbf{User Prompt:} \\
        Read a post from subreddit "\{community\}": "\{context\}".  \\ \\
        
        Choose the correct explanation of the word "\{term\}" from the options: "\{options\}".  \\ \\
        
        Provide as output only the correct explanation. \\
        \bottomrule
    \end{tabular}
    \caption{Prompt for the evaluation task word sense disambiguation. \{community\}, \{term\}, \{context\}, and \{options\} will be replaced with the specific community name, term, context and options. The instruction is adapted from \citet{meconi-etal-2025-large}.}
    \label{tab:prompt_wsd}
\end{table*}

\begin{table*}[h]
    \centering
    \footnotesize
    \begin{tabular}{p{0.95\linewidth}}
        \toprule
        \textbf{User Prompt:} \\
        Read a post from subreddit "\{community\}": "\{context\}".  \\ \\
        
        Choose the correct Name Entity Type of the word "\{term\}" from the options: PERSON, GROUP, LOCATION, CORPORATION, PRODUCT, CREATIVE\_WORK or O.  \\ \\
        
        Description of Name Entity Type: \\
        PERSON: Names of people (e.g. Virginia Wade). Don't mark people that don't have their own name. Fictional people can be included, as long as they're referred to by name (e.g. Harry Potter). \\
        GROUP: Names of groups (e.g. Nirvana, San Diego Padres). Don't mark groups that don't have a specific, unique name, or companies (which should be marked corporation). \\
        LOCATION: Names that are locations (e.g. France). Don't mark locations that don't have their own name. Fictional locations can be included, as long as they're referred to by name (e.g. Hogwarts). \\
        CORPORATION: Names of corporations (e.g. Google). Don't mark locations that don't have their own name. \\
        PRODUCT: Name of products (e.g. iPhone). Don't mark products that don't have their own name. Fictional products can be included, as long as they're referred to by name (e.g. Everlasting Gobstopper). It's got to be something you can touch, and it's got to be the official name. \\
        CREATIVE\_WORK: Names of creative works (e.g. Bohemian Rhapsody). The work should be created by a human, and referred to by its specific name. \\
        O: Not an name entity \\ \\
        
        Provide as output only the Name Entity Type. \\
        \bottomrule
    \end{tabular}
    \caption{Prompt for the evaluation task named entity recognition.  \{community\}, \{context\}, and \{term\} will be replaced with the specific community name, context and term.}
    \label{tab:prompt_ner}
\end{table*}

\end{document}